\documentclass[11pt]{article}
\usepackage[margin=1in]{geometry}
\usepackage{times}
\usepackage[utf8]{inputenc}
\usepackage[T1]{fontenc}
\usepackage[round,authoryear]{natbib}
\usepackage{url}
\usepackage[colorlinks,allcolors=blue!60!black]{hyperref}
\usepackage[small]{caption}
\usepackage{graphicx}
\usepackage{amsmath}
\usepackage{amssymb}
\usepackage{amsthm}
\usepackage{booktabs}
\usepackage{algorithm}
\usepackage{algorithmic}
\usepackage{xcolor}
\usepackage{tikz}
\usetikzlibrary{arrows.meta,calc,positioning}
\usepackage{pgfplots}

\pgfplotsset{compat=1.16}
\newtheorem{theorem}{Theorem}
\newtheorem{lemma}[theorem]{Lemma}
\newtheorem{proposition}[theorem]{Proposition}
\newtheorem{corollary}[theorem]{Corollary}
\newtheorem{definition}[theorem]{Definition}
\newtheorem{alemma}{Lemma}[section]
\newtheorem{aremark}[alemma]{Remark}

\newcommand{\R}{\mathbb{R}}
\newcommand{\E}{\mathbb{E}}
\renewcommand{\P}{\mathbb{P}}
\newcommand{\Var}{\operatorname{Var}}
\newcommand{\TV}{\operatorname{TV}}
\newcommand{\sign}{\operatorname{sign}}
\newcommand{\conv}{\operatorname{conv}}
\newcommand{\Phibar}{\bar\Phi}
\newcommand{\snr}{\beta}
\newcommand{\Hyp}{\mathcal{H}}

\definecolor{trunkgray}{HTML}{888780}
\definecolor{trunkfill}{HTML}{F1EFE8}
\definecolor{brA}{HTML}{993C1D}
\definecolor{brAfill}{HTML}{FAECE7}
\definecolor{brB}{HTML}{0C447C}
\definecolor{brBfill}{HTML}{E6F1FB}
\definecolor{subjA}{HTML}{3C3489}
\definecolor{subjB}{HTML}{854F0B}

\title{When Is Branching Structure Learnable?\\ Detection and Assignment Thresholds from \\Sparse Longitudinal Data}
\author{Tawsik Jawad \qquad Vikram Ravindra\\[4pt]
Department of Computer Science\\ University of Cincinnati\\
\texttt{jawadkk@mail.uc.edu}\\ \texttt{ravindvm@ucmail.uc.edu}}
\date{}

\begin{document}

\maketitle

\begin{abstract}
Many sequential processes share an early course and then split into distinct branches. Algorithms that learn such branching structure are widely used, but it is not known how much data they need, or when a learned split could have been told apart from a single unbranched course. We answer this in the setting where each observation's position along the progression (its progression time) is known. We show that a matched-filter summary loses no information, so that the timing of observations matters only through a single per-unit exposure $R$, and the problem is governed by the signal-to-noise ratio $\snr^2=\delta^2R/\sigma^2$, where $\delta$ is the branch separation and $\sigma$ the noise level. Learning the structure then splits into three tasks with different thresholds: detecting a branch needs $\snr^2=\Theta(\sqrt{p/n})$, assigning most units needs $\snr=\Theta(1)$, and assigning every unit needs $\snr^2\approx2\log n$. As the number of units $n$ grows, the first falls, the second is unchanged, and the third rises. We prove matching bounds for detection, an impossibility result and a spectral algorithm for assignment, and show that the impossibility results hold when progression time must be learned. Without a noise model, detection depends on how units deviate from the trunk, and when the deviations are only known to be unimodal it is no easier than assigning most units. With four observations per unit, archetypal analysis, Slingshot, and a deep clustering model report a branch in 45--100\% of draws on no-branch controls from a turbofan simulator and lineage-traced cells, whereas our test reports none and detects the true branch with sufficiently many observations.
\end{abstract}
\section{Introduction}
\label{sec:intro}

Many sequential processes begin alike and then diverge. Turbofan engines from the same fleet wear alike until one fault, in the compressor or in the fan, takes over and drives each engine toward failure along its own path~\citep{saxena2008damage}. Blood progenitor cells share a common state before committing to distinct fates, such as neutrophils or monocytes~\citep{weinreb2020lineage}. Tumors grow before taking on distinct radiological patterns. In each case, a learner sees a population of short, noisy, high-dimensional sequences, and the target is a latent structure: is there a branch point, and to which branch does a given sequence belong?

Unsupervised methods learn such structures across these fields: failure-mode discovery in prognostics~\citep{fu2024degradation}, growth mixture models in education and the social sciences~\citep{muthen1999finite}, subtype-and-stage and latent-time models for disease progression~\citep{young2018sustain,viani2025dpmost,schiratti2015mixed}, and branching trajectory inference for single cells~\citep{street2018slingshot,wolf2019paga}. Each method returns a branching structure when queried, even when there is none: on no-branch controls from a turbofan simulator and from lineage-traced cells, archetypal analysis, Slingshot and a deep clustering model report a branch in 45--100\% of draws (Section~\ref{sec:experiments}). The learning-theoretic question has received less attention: \emph{how much data, and what kind, does it take before a branching structure is learnable at all?} Below that point, no algorithm can tell a learned split from a single unbranched course.

We answer this question in the following setting. Each observation's position along the progression axis, its \emph{progression time} (called ``pseudotime'' in single-cell analysis, and ``disease stage'' or ``latent time'' in progression modeling), is known. We assume Gaussian noise and two branches. We show that the impossibility results continue to hold when progression time is learned (Proposition~\ref{prop:transfer}), and that without a noise model detection enters two further regimes (Proposition~\ref{prop:hetero}).

\begin{figure}[t]
\centering
\begin{minipage}[b]{0.42\textwidth}\centering
\begin{tikzpicture}[scale=0.55,font=\scriptsize,
  hv/.style={circle,fill=#1,inner sep=1.1pt},
  vA/.style={circle,fill=subjA,inner sep=0.9pt},
  vB/.style={circle,fill=subjB,inner sep=0.9pt},
  pathA/.style={subjA,line width=0.8pt,dotted,line cap=round},
  pathB/.style={subjB,line width=0.8pt,dotted,line cap=round}]
\draw[-{Stealth[length=4pt]},thick,black!55] (0,0) -- (11.6,0)
  node[below left=1pt and 0pt,text=black!70]{progression time $\tau$};
\draw[dashed,black!35] (4.6,0.15) -- (4.6,5.3);
\node[text=black!70] at (4.6,-0.45) {$\tau^\ast$};
\fill[trunkfill] (0.5,1.3)--(1.1,3.0)--(3.4,3.4)--(4.2,2.4)--(3.4,1.3)--cycle;
\draw[trunkgray,line width=0.8pt] (0.5,1.3)--(1.1,3.0)--(3.4,3.4)--(4.2,2.4)--(3.4,1.3)--cycle;
\foreach \p in {(0.5,1.3),(1.1,3.0),(3.4,3.4),(4.2,2.4),(3.4,1.3)} \node[hv=trunkgray] at \p {};
\node[text=trunkgray] at (1.9,0.75) {trunk $\mathcal{A}_0$};
\fill[brAfill] (4.2,2.4)--(3.4,3.4)--(6.3,4.7)--(8.5,5.1)--(9.1,3.9)--(6.6,3.1)--cycle;
\draw[brA,line width=0.8pt] (4.2,2.4)--(3.4,3.4)--(6.3,4.7)--(8.5,5.1)--(9.1,3.9)--(6.6,3.1)--cycle;
\foreach \p in {(6.3,4.7),(8.5,5.1),(9.1,3.9),(6.6,3.1)} \node[hv=brA] at \p {};
\node[text=brA,anchor=west] at (9.15,3.85) {$H_+$};
\fill[brBfill] (3.4,1.3)--(4.2,2.4)--(6.6,2.55)--(8.6,1.9)--(8.4,0.7)--(5.6,0.85)--cycle;
\draw[brB,line width=0.8pt] (3.4,1.3)--(4.2,2.4)--(6.6,2.55)--(8.6,1.9)--(8.4,0.7)--(5.6,0.85)--cycle;
\foreach \p in {(6.6,2.55),(8.6,1.9),(8.4,0.7),(5.6,0.85)} \node[hv=brB] at \p {};
\node[text=brB,anchor=west] at (8.55,0.6) {$H_-$};
\draw[black!55,line width=1.1pt] (3.4,3.4)--(4.2,2.4)--(3.4,1.3);
\node[text=black!70] at (8.0,2.85) {notch};
\draw[pathA,-{Stealth[length=3pt]}]
  (0.9,2.15) to[out=15,in=200] (3.7,2.55) to[out=20,in=210] (6.5,4.0) to[out=25,in=200] (9.8,5.05);
\foreach \p in {(0.9,2.15),(2.3,2.4),(5.1,3.1),(6.9,4.1)} \node[vA] at \p {};
\node[text=subjA,anchor=west] at (9.85,5.05) {$z_i=+1$};
\draw[pathB,-{Stealth[length=3pt]}]
  (1.0,1.95) to[out=-8,in=170] (3.6,1.9) to[out=-10,in=160] (6.4,1.55) to[out=-8,in=175] (9.8,1.35);
\foreach \p in {(1.6,1.93),(3.6,1.9),(4.8,1.75),(7.3,1.4)} \node[vB] at \p {};
\node[text=subjB,anchor=west] at (9.85,1.35) {$z_{i'}=-1$};
\end{tikzpicture}

{\small (a)}
\end{minipage}\hfill
\begin{minipage}[b]{0.19\textwidth}\centering
\begin{tikzpicture}[scale=0.62,font=\scriptsize]
\coordinate (c) at (0,0);
\coordinate (bp) at (2.457,1.721);
\coordinate (bm) at (2.457,-1.721);
\coordinate (M) at (2.457,0);
\coordinate (F) at (1.648,1.155);
\fill[black!6] (c)--(bp)--(bm)--cycle;
\draw[black!40,dashed] (bp)--(bm);
\draw[brA,line width=1.1pt] (c)--(bp);
\draw[brB,line width=1.1pt] (c)--(bm);
\draw[black!60] (35:0.7) arc[start angle=35,end angle=-35,radius=0.7];
\draw[black!55,densely dashed] (c)--(M);
\draw[black!60] ($(M)+(-0.18,0)$) -- ++(0,-0.18) -- ++(0.18,0);
\node at (0.92,0.24) {$\theta$};
\node[text=black!70] at (1.55,-0.19) {$s$};
\draw[-{Stealth[length=3pt]},black!70] ($(M)+(0.3,-1.55)$) -- ($(M)+(0.3,-0.65)$) node[midway,right]{$u$};
\draw[{Stealth[length=3pt]}-{Stealth[length=3pt]},black!70] (M) -- (F)
  node[pos=0.55,below left=-2pt]{$h$};
\draw[{Stealth[length=3pt]}-{Stealth[length=3pt]}] ($(M)+(0.3,0)$) -- ($(bp)+(0.3,0)$)
  node[midway,right]{$\delta$};
\node[circle,fill=black!50,inner sep=0.9pt] at (M) {};
\node[circle,fill=trunkgray,inner sep=1.3pt,label=left:{$c$}] at (c) {};
\node[circle,fill=brA,inner sep=1.3pt,label=above:{$b_+$}] at (bp) {};
\node[circle,fill=brB,inner sep=1.3pt,label=below:{$b_-$}] at (bm) {};
\node[text=black!60] at (1.78,-0.6) {notch};
\end{tikzpicture}

{\small (b)}
\end{minipage}\hfill
\begin{minipage}[b]{0.33\textwidth}\centering
\begin{tikzpicture}
\begin{axis}[
  width=0.94\linewidth, height=4.1cm,
  xmode=log, ymode=log,
  xmin=50, xmax=100000, ymin=0.01, ymax=100,
  xlabel={number of units $n$}, ylabel={threshold on $\snr^2$},
  tick label style={font=\scriptsize}, label style={font=\footnotesize},
]
\addplot[domain=50:100000, samples=80, very thick, color=brA] {2*ln(x)};
\node[anchor=north east,font=\tiny,text=brA] at (axis cs:90000,15) {assign every unit};
\addplot[domain=50:100000, samples=2, very thick, color=trunkgray] {2.706};
\node[anchor=north east,font=\tiny,text=black!60] at (axis cs:90000,2.5) {assign 95\%};
\addplot[domain=50:100000, samples=80, very thick, color=brB] {sqrt(50/x)};
\node[anchor=south west,font=\tiny,text=brB] at (axis cs:60,0.04) {detect};
\end{axis}
\end{tikzpicture}

{\small (c)}
\end{minipage}
\caption{\textbf{(a)} A branching archetypal trajectory: a shared trunk hull splits past $\tau^\ast$ into branch hulls $H_\pm$ (only the part each branch adds is drawn). Dotted paths are two sparsely observed units. The notch between branches is empty, so $H_+\cup H_-$ is not convex. \textbf{(b)} Two branches of length $\kappa$ at angle $\theta$ from the trunk exit point $c$. The bisector $s$ is perpendicular to the branch direction $u$. Learnability depends on the half-separation $\delta=\kappa\sin(\theta/2)$, not on the notch depth $h=\delta\cos(\theta/2)$ (Appendix~L). \textbf{(c)} Three learning thresholds for $p=50$. Each curve shows the value of $\snr^2$ above which a task becomes possible. The detection threshold scales as $\sqrt{p/n}$ (with the constant set to one). Assigning 95\% of units requires a signal-to-noise ratio of $\snr\approx1.64$, and assigning every unit requires $\snr^2\approx2\log n$. As the number of units grows, detection becomes easier, partial assignment is unaffected, and exact assignment becomes harder.}
\label{fig:overview}
\vspace{-3mm}
\end{figure}
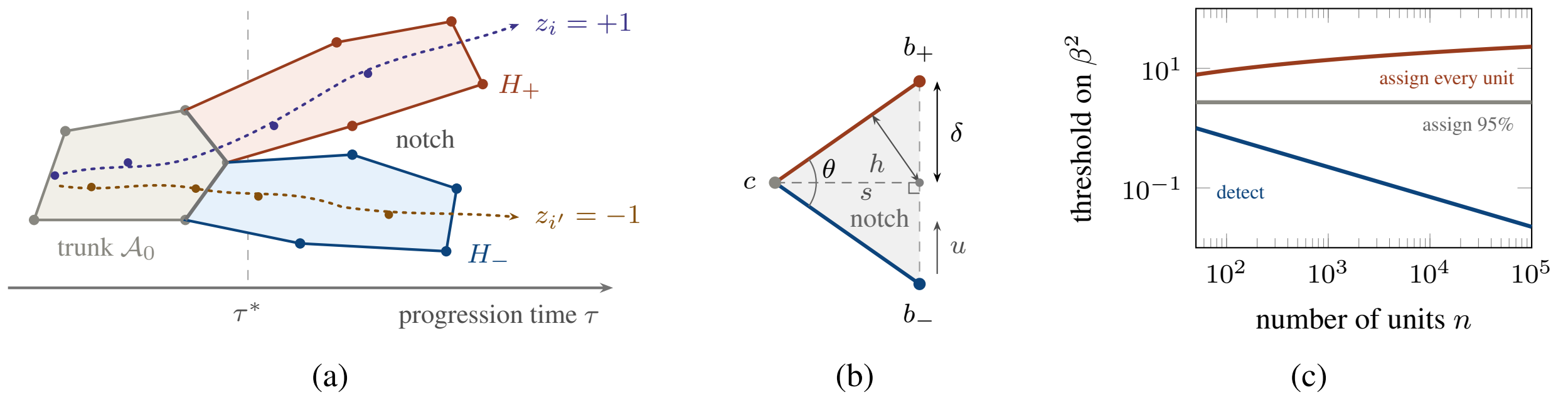

\paragraph{Problem parameters.} Let $n$ be the number of \emph{units}, the entities followed over time (for example, patients, engines, or clones of cells), and let $p$ be the dimension of each observation. At full divergence, the two branches are $2\delta$ apart. Noise has standard deviation $\sigma$ in each coordinate. Each unit $i$ has a \emph{post-branch exposure} $R_i$, which measures how much information about its branch the unit carries: each observation after the branch point contributes the square of how far the unit has moved onto its branch (Section~\ref{sec:model}). When all units have the same exposure $R$, a single signal-to-noise ratio, $\snr^2=\delta^2R/\sigma^2$, governs every result below.

\paragraph{Contributions.}
(1)~\emph{Learning a branch is three tasks, not one} (Theorems~\ref{thm:detect}--\ref{thm:spectral}, Figure~\ref{fig:overview}c). Detecting a branch, assigning most units, and assigning every unit have thresholds $\snr^2=\Theta(\sqrt{p/n})$, $\snr=\Theta(1)$, and $\snr^2\approx2\log n$, respectively. As the number of units grows, these thresholds move in different directions, so a claim of learned structure must state which task it refers to.
(2)~\emph{Exposure governs learnability} (Definition~\ref{def:summary}, Lemma~\ref{lem:reduction}). A matched-filter summary reduces the longitudinal problem exactly to a symmetric two-component Gaussian mixture, and every detail of the sampling enters through each unit's exposure, which weights late observations quadratically more than early ones. Because the reduction is exact, bounds for the mixture hold for longitudinal data without loss: second-moment arguments~\citep{ingster2003nonparametric,banks2018information} give matching bounds for detection, a spectral algorithm attains the oracle for partial assignment~\citep{lu2016lloyd}, and the exact-assignment threshold matches the sharp result of \citet{ndaoud2022sharp}. It also yields a rule for when to observe.
(3)~\emph{Limits for practical methods} (Proposition~\ref{prop:transfer}). The impossibility results continue to hold when progression time must be learned, provided that time warps and label delays carry no information about branch membership.
(4)~\emph{A diagnosis of false branches} (Section~\ref{sec:experiments}). Methods that choose a model's size by how well it reconstructs the observations, such as archetypal analysis with BIC, Slingshot and a deep clustering model, report branches where none exist on a turbofan simulator and on lineage-traced cells. On simulated data, archetypal analysis over-reports branches, while Slingshot and the deep model miss branches that are present. Under progression-time error, the trunk-projected test stays near its 5\% level (3.5--9\%), and on real data the dip test reports no branch on either no-branch control while detecting the branch once units are observed often enough.
(5)~\emph{Detection without a noise model} (Proposition~\ref{prop:hetero}). When units deviate from the trunk in their own ways, detection depends on the ratio $b$ of branch signal to that variation. It needs $b=\Theta(n^{-1/4})$ when the deviations are Gaussian, and $b>1$ for every $n$ when they are only known to be unimodal, so that detection becomes no easier than assignment. Real data fall in the last regime, which explains why detection there needs more observations than assignment.

Proofs are provided in Appendices~A--E.

\section{Problem Setup}
\label{sec:setup}

\paragraph{Notation.} Each observation is a vector in $\R^p$. We write $\|\cdot\|$ for the Euclidean norm of a vector and the operator norm of a matrix, $S^{p-1}$ for the unit sphere in $\R^p$, and $(a)_+=\max(a,0)$ for the positive part. The standard normal distribution function is $\Phi$, and $\Phibar=1-\Phi$ is its upper tail. The symbols $O$, $\Omega$, and $\Theta$ hide absolute constants, which do not depend on $n$, $p$, or $\snr$. Limits and $o(1)$ terms are taken as $n\to\infty$.

\subsection{Model}
\label{sec:model}

Each observation has a \emph{progression time} $\tau\in[0,1]$, its position along the progression. Up to a \emph{branch point} $\tau^\ast\in(0,1)$, all units follow a shared mean trajectory $\mu:[0,1]\to\R^p$. After $\tau^\ast$, the two branches leave the trunk in opposite directions. The \emph{branch weight} $\rho:[0,1]\to[0,1]$ measures how far a unit has moved onto its branch: $\rho(\tau)=0$ for $\tau\le\tau^\ast$, and $\rho$ grows to $\rho(1)=1$, by default linearly, $\rho(\tau)=((\tau-\tau^\ast)/(1-\tau^\ast))_+$. The \emph{half-separation} $\delta\ge0$ is half the distance between the branches when $\rho=1$. A unit on branch $z_i\in\{\pm1\}$ then has mean $\mu(\tau)+z_i\delta\rho(\tau)u$, where $u\in S^{p-1}$ is a fixed unit vector, the \emph{branch direction}.

\begin{definition}[Branching model with known progression time]
\label{def:model}
Unit $i\in\{1,\dots,n\}$ has a branch label $z_i\in\{\pm1\}$, with $z=(z_1,\dots,z_n)$ iid uniform, and $m_i\ge1$ observations at known progression times $\tau_{i1},\dots,\tau_{im_i}$. Observation $j$ is
\begin{equation}
\label{eq:model}
x_{ij}=\mu(\tau_{ij})+z_i\,\delta\,\rho(\tau_{ij})\,u+\sigma\varepsilon_{ij},
\end{equation}
with $\varepsilon_{ij}\sim \mathcal{N}(0,I_p)$ iid and independent of $z$. The functions $\mu,\rho$ and the noise level $\sigma>0$ are known; $u$ and $\delta$ are unknown. The null (a single trunk) is $\delta=0$. $P_{\delta,u}$ is the law of all observations, and $P_0$ the law under $\delta=0$.
\end{definition}

Progression times are a fixed design. The \emph{post-branch exposure} and \emph{signal-to-noise ratio} of unit $i$ are
\[
R_i=\sum_{j=1}^{m_i}\rho(\tau_{ij})^2,\qquad \snr_i=\delta\sqrt{R_i}/\sigma.
\]
Our results take equal exposure, $R_i=R$, and write $\snr=\delta\sqrt R/\sigma$.

\subsection{Learning Tasks}
\label{sec:tasks}

\textbf{(T1) Detection.} Test $\Hyp_0:\delta=0$ against $\Hyp_1:\delta>0$ with $u$ unknown. A test $\psi\in\{0,1\}$ is a function of the data, with risk $P_0(\psi=1)+\sup_uP_{\delta,u}(\psi=0)$.

\noindent\textbf{(T2) Partial assignment.} Estimate $z$ by $\hat z\in\{\pm1\}^n$, with misassignment rate\[\mathrm{err}(\hat z,z)=n^{-1}\min_{\zeta\in\{\pm1\}}\#\{i:\hat z_i\ne\zeta z_i\}.\]The global sign $\zeta$ is needed because $(u,z)$ and $(-u,-z)$ are considered the same, so the branches can be named either way.

\noindent\textbf{(T3) Exact assignment.} Achieve $\hat z\in\{z,-z\}$ with probability tending to one.

\subsection{Branching Archetypal Analysis}
\label{sec:object}

Definition~\ref{def:model} is the two-branch case of a \emph{branching
archetypal trajectory}, which adds a progression-time axis to archetypal
analysis~\citep{cutler1994archetypal} (Figure~\ref{fig:overview}a).
Archetypal analysis describes each observation as a convex combination of
a few extreme points, called archetypes. In our setting, all units share
a \emph{trunk}, a polytope with vertices (archetypes) $\mathcal{A}_0$.
After the branch point, branch $\ell \in \{+,-\}$ adds new vertices
$\mathcal{B}_\ell$, and a unit on branch $\ell$ lies in the hull
$H_\ell = \conv(\mathcal{A}_0 \cup \mathcal{B}_\ell)$. Mixtures of vertices
from both branches form a \emph{notch}, which lies in $\conv(H_+\cup H_-)$
but in neither $H_+$ nor $H_-$. No unit occupies it, because no unit is on
both branches, so each branch is modeled by its own hull.


Now suppose each branch has a single new vertex, $b_+$ and $b_-$. Let
$\bar b = \tfrac12(b_+ + b_-)$ be their midpoint and
$d = \tfrac12(b_+ - b_-)$ their half-difference, so that
$b_\pm = \bar b \pm d$. We write $\delta = \|d\|$ for the half-separation
and $u = d/\delta$ for the branch direction. Let $c(\tau)$ be the trunk
position at progression time $\tau$, and let $\rho(\tau) \in [0,1]$ be the
weight a unit places on its branch vertex ($\rho = 0$ before the branch
point). A unit on branch $\pm$ then sits at
\begin{equation*}
  (1-\rho(\tau))\,c(\tau) + \rho(\tau)\,b_\pm
  \;=\; \mu(\tau) \pm \rho(\tau)\,\delta\,u,
\end{equation*}
where $\mu(\tau) = (1-\rho(\tau))\,c(\tau) + \rho(\tau)\,\bar b$ is shared
by both branches. This is exactly the mean in~\eqref{eq:model}. The two
branches are therefore $2\delta\rho(\tau)$ apart at progression time
$\tau$.

If both branches have length $\kappa=\|b_\pm-c\|$ from the exit point $c=c(\tau^\ast)$ and meet at angle $\theta\in(0,\pi]$, let $s$ be the unit bisector of $b_+-c$ and $b_--c$. Since $b_+-c$ and $b_--c$ have equal length, $u\perp s$, and $b_\pm=c+\kappa\cos(\theta/2)s\pm\kappa\sin(\theta/2)u$, so $\delta=\kappa\sin(\theta/2)$ (Figure~\ref{fig:overview}b). Both branches share the component $\kappa\cos(\theta/2)$ along $s$, which is absorbed into $\mu$.

\paragraph{Fitting the archetypal object.} The branch archetypes are $b_\pm=\bar b\pm\delta u$, so given the trunk and the mixing weight, fitting the object means choosing $\delta u$ and the branch labels. Section~\ref{sec:results} shows that the assignment procedure we analyze is a relaxation of the least-squares fit. The lower bounds apply to every fitting procedure, archetypal or not.


\section{Main Results}
\label{sec:results}

In this section, we answer one question for each task: how large must $\snr$ be before the task is possible, and can a simple procedure succeed once it is? The argument has four steps. First, a reduction (Definition~\ref{def:summary} and Lemma~\ref{lem:reduction}) compresses each unit's sequence into a single vector and shows that nothing is lost. Learning the branching structure is equivalent to learning a symmetric two-component Gaussian mixture, and every detail of the sampling enters only through the exposures $R_i$. Second, for each task we pair a lower bound, which no method can beat, with a procedure that attains it. For detection, Theorem~\ref{thm:detect} gives both sides at $\snr^2=\Theta(\sqrt{p/n})$. For assignment, Proposition~\ref{prop:oracle} sets the benchmark of an oracle that knows the branch direction, Theorem~\ref{thm:exact-lower} shows that no method can assign every unit below $\snr^2\approx2\log n$, and Theorem~\ref{thm:spectral} shows that a spectral algorithm matches the oracle to first order. Corollary~\ref{cor:assign} combines them into the partial and exact assignment thresholds. Third, Proposition~\ref{prop:transfer} shows that the lower bounds remain valid when progression time must be learned, so they limit every practical method. Fourth, Proposition~\ref{prop:hetero} asks what remains of detection when units also deviate from the trunk in their own ways. Together, these results show that the three tasks have different thresholds, and that the thresholds move in different directions as the number of units grows. Each result below is accompanied by a proof sketch. Full proofs are provided in Appendices~A--E.

\begin{definition}[Matched-filter summary]
\label{def:summary}
For a unit with $R_i>0$, its \emph{matched-filter summary} is
\[
y_i=R_i^{-1/2}\sum_j\rho(\tau_{ij})\big(x_{ij}-\mu(\tau_{ij})\big).
\]
\end{definition}

The summary weights each residual from the trunk by the branch weight $\rho(\tau_{ij})$, which is the shape of the branch signal over progression time, and divides by $\sqrt{R_i}$ so that the weights have unit norm. In signal processing, such a weighting is called a matched filter: it is the linear summary that maximizes the signal-to-noise ratio for a signal of known shape.

\begin{lemma}[Matched-filter reduction]
\label{lem:reduction}
For each unit with $R_i>0$, $y_i=z_i\delta\sqrt{R_i}\,u+\sigma\xi_i$, where the $\xi_i\sim \mathcal{N}(0,I_p)$ are independent of $z$. Moreover, $y=(y_i)_{i:R_i>0}$ is sufficient for the labels $z$, the half-separation $\delta$ and the branch direction $u$, and units with $R_i=0$ carry no information about them.
\end{lemma}

\begin{proof}[Proof sketch]
Subtracting the shared mean in~\eqref{eq:model},
weighting each residual by $\rho_{ij}=\rho(\tau_{ij})$,
and summing over observations gives
$\sum_j\rho_{ij}(x_{ij}-\mu(\tau_{ij}))=z_i\delta R_i u+\sigma\sum_j\rho_{ij}\varepsilon_{ij}$.
Dividing by $\sqrt{R_i}$ yields
$y_i=z_i\delta\sqrt{R_i}u+\sigma\xi_i$, where
$\xi_i=R_i^{-1/2}\sum_j\rho_{ij}\varepsilon_{ij}\sim \mathcal{N}(0,I_p)$ since the
weights have unit norm. In the Gaussian
log-likelihood, these parameters enter only through $\langle u,y_i\rangle$ and $R_i$, so the
factorization theorem gives sufficiency. The full derivation is provided
in Appendix~A.
\end{proof}

Lemma~3 reduces each unit's observations to a single
$p$-dimensional vector without losing information about
the branching parameters. Under equal exposure
$R_i=R$, learning the branching structure reduces to
learning a symmetric two-component Gaussian mixture
$y_i=z_i\nu+\sigma\xi_i$, with
$\nu=\delta\sqrt{R}u$. The sampling schedule enters
the reduced model entirely through $R$.

The quadratic dependence of $R_i$ on branch progress
admits three complementary interpretations.
(i)~$\delta^2R_i=\sum_j\|\delta\rho_{ij}u\|^2$
is the accumulated branch signal energy.
(ii)~Among linear summaries $\sum_jw_j(x_{ij}-\mu(\tau_{ij}))$
of a unit's residuals, the matched-filter weights
$w_j\propto\rho_{ij}$ maximize the squared
signal-to-noise ratio, by Cauchy--Schwarz,
attaining $\snr_i^2=\delta^2R_i/\sigma^2$; by sufficiency, no other statistic does better.
(iii)~The Kullback--Leibler divergence between the
two conditional distributions of $y_i$ given
$z_i=\pm1$ is $2\snr_i^2$.
Derivations appear in Appendix~A.
Since an observation contributes $\rho_{ij}^2$, late observations dominate: one at $\rho=1$ is worth four at $\rho=\frac12$, or a hundred at $\rho=0.1$.

\begin{theorem}[Detection]
\label{thm:detect}
Let $\alpha\in(0,1)$ with $n\alpha\ge16$.
(a)~Reject $\Hyp_0$ when $T=\sum_i(\|y_i\|^2-p\sigma^2)>\sigma^2\sqrt{4np/\alpha}$. If $\snr^2\ge8\sqrt{p/(n\alpha)}$, the probability of a false detection, $P_0(\psi=1)$, and the probability of a missed detection, $\sup_uP_{\delta,u}(\psi=0)$, are each at most $\alpha/2$.
(b)~If $\snr^2\le\sqrt{c_0p/n}$ for some $c_0\le\frac12$, then for every test the false-detection and missed-detection probabilities sum to at least $1-\sqrt{c_0}/2$.
\end{theorem}

Detection gets easier with more units, because evidence for a branch accumulates across units even when no single unit is informative, and the test needs no knowledge of $u$. The detection threshold is $\snr^2=\Theta(\sqrt{p/n})$.

\begin{proof}[Proof sketch]
(a)~Per unit, $\E[\|y_i\|^2]-p\sigma^2=\sigma^2\snr^2$ and $\mathrm{Var}[\|y_i\|^2]=\sigma^4(4\snr^2+2p)$, so under $\Hyp_0$ the statistic $T$ has mean $0$ and variance $2np\sigma^4$, and under $\Hyp_1$ mean $n\sigma^2\snr^2$. Chebyshev's inequality bounds both probabilities. (b)~Put a uniform prior on $u$ and let $\bar P_1$ be the resulting mixture. For one unit the likelihood ratios satisfy $\E_0[L(u)L(u')]=\cosh(\snr^2\langle u,u'\rangle)$, so
\begin{align*}
1+\chi^2(\bar P_1\|P_0)&=\E[\cosh(\snr^2q)^n]\le\E[e^{n\snr^4q^2/2}]\\
&\le\big(1-n\snr^4/p\big)^{-1/2},
\end{align*}
with $q=\langle u,u'\rangle$ for independent uniform $u,u'$, using that $q^2\sim\mathrm{Beta}(\frac12,\frac{p-1}2)$ has a moment generating function dominated term by term by that of $\chi^2_1/p$. When $n\snr^4\le c_0p$ this gives $\chi^2\le c_0$, and the total variation distance satisfies $\TV\le\frac12\sqrt{\chi^2}$.
\end{proof}

The test uses $\sigma$. Pre-branch observations have $\rho=0$, so they estimate $\sigma^2$; about one per unit changes only the constants.

\begin{proposition}[Oracle benchmark]
\label{prop:oracle}
If $u$ and $\delta$ are known, every estimator of $z_i$ errs with probability at least $\Phibar(\snr)$, the standard normal upper tail at $\snr$, with equality for $\sign\langle y_i,u\rangle$.
\end{proposition}
\begin{proof}
Given $u$, the other units are independent of $z_i$, and $\langle y_i,u\rangle=z_i\delta\sqrt R+\sigma g$ with $g\sim \mathcal{N}(0,1)$; the Bayes rule is its sign, with error $\Phibar(\snr)$.
\end{proof}

\begin{theorem}[Exact assignment lower bound]
\label{thm:exact-lower}
With a uniform prior on $u$, every estimator $\hat z(y)$ satisfies $\P(\hat z\in\{z,-z\})\le2\exp(-n\Phibar(\snr))$. Hence exact assignment fails if $\snr^2\le(2-c_1)\log n$ for a fixed $c_1\in(0,2)$.
\end{theorem}

\begin{proof}[Proof sketch]
The map $(u,z)\mapsto(-u,-z)$ leaves the data unchanged, so $\P(\hat z\in\{z,-z\})\le2\P(\hat z=z)$. An estimator that also knows $u$ does at least as well, and given $u$ the labels are conditionally independent, so $\P(\hat z=z)\le(1-\Phibar(\snr))^n$ by Proposition~\ref{prop:oracle}. Mills' ratio gives $n\Phibar(\snr)\to\infty$ when $\snr^2\le(2-c_1)\log n$.
\end{proof}

\begin{algorithm}[t]
\caption{Spectral branch assignment with sample splitting}
\label{alg:spectral}
\begin{algorithmic}[1]
\REQUIRE summaries $y_1,\dots,y_n$ (Lemma~\ref{lem:reduction}), $n$ even
\STATE Split the units uniformly at random into halves $\mathcal I_1,\mathcal I_2$
\FOR{$k=1,2$}
\STATE $\hat\Sigma_k\leftarrow\frac2n\sum_{i\in\mathcal I_k}y_iy_i^\top$; \ $\hat u_k\leftarrow$ top eigenvector of $\hat\Sigma_k$
\ENDFOR
\STATE If $\langle\hat u_1,\hat u_2\rangle<0$, set $\hat u_2\leftarrow-\hat u_2$
\STATE $\hat z_i\leftarrow\sign\langle y_i,\hat u_2\rangle$ for $i\in\mathcal I_1$; \ $\hat z_i\leftarrow\sign\langle y_i,\hat u_1\rangle$ for $i\in\mathcal I_2$
\RETURN $\hat z$
\end{algorithmic}
\end{algorithm}

Algorithm~\ref{alg:spectral} is a relaxed least-squares fit of the archetypal object of Section~\ref{sec:object}. Given the trunk and the mixing weight, and with equal exposures, the fit minimizes $\sum_{i,j}\|x_{ij}-\mu(\tau_{ij})-z_i\rho(\tau_{ij})\,\delta u\|^2$ over $\delta u$ and $z$. Minimizing over $\delta u$ leaves $\max_{z\in\{\pm1\}^n}\|\sum_iz_iy_i\|^2$ (Appendix~F). Replacing the labels by a real vector of the same norm gives the top eigenvector, as for $k$-means~\citep{ding2004kmeans}, and alternating between labels and archetypes is Lloyd's algorithm on the summaries. We analyze one archetype per branch, with a known mixing weight $\rho$ of any shape.

\begin{theorem}[Spectral assignment]
\label{thm:spectral}
Let $\hat z$ be the output of Algorithm~\ref{alg:spectral}. For $\eta\in(0,1)$ let $r_\eta=\sqrt{2(p+\log\frac1\eta)/n}+2(p+\log\frac1\eta)/n$ and $\gamma_\eta=2C(1+\snr^{-2})r_\eta$, with $C$ an absolute constant. If $\gamma_\eta<1/\sqrt2$, then with probability at least $1-2\eta$, $\E[\mathrm{err}(\hat z,z)\mid\hat u_1,\hat u_2]\le\Phibar(\snr\sqrt{1-\gamma_\eta^2})$.
\end{theorem}

\begin{proof}[Proof sketch]
$\E[y_iy_i^\top]=\sigma^2(I_p+\snr^2uu^\top)$ has eigengap $\sigma^2\snr^2$. The summaries have Gaussian-like tails in every direction, so covariance concentration~\citep{vershynin2018high} bounds $\|\hat\Sigma_k-\E[y_iy_i^\top]\|$, and the Davis--Kahan theorem~\citep{yu2015useful} gives $\sin\angle(\hat u_k,u)\le\gamma_\eta$, where $\angle(a,b)\in[0,\pi/2]$ is the angle between the lines spanned by $a$ and $b$. Since $\gamma_\eta<1/\sqrt2$, the sign step aligns both halves with the same $\pm u$. Each $\hat u_k$ is independent of the other half, so a unit there is misassigned with probability exactly $\Phibar(\snr|\langle u,\hat u_k\rangle|)$.
\end{proof}

\begin{corollary}[Assignment thresholds]
\label{cor:assign}
Let $p=o(n)$. (a)~If $\snr^2/\sqrt{p/n}\to\infty$, the spectral algorithm misassigns a fraction $\Phibar(\snr(1-o(1)))$ of units, matching the oracle; a target rate $\eta_0$ needs $\snr\approx\Phibar^{-1}(\eta_0)$, independent of $n$. (b)~If $p\log n=o(n)$ and $\snr^2\ge(2+c_1)\log n$, it assigns every unit correctly with probability tending to one. The exact threshold is thus $\snr^2=(2+o(1))\log n$.
\end{corollary}

\begin{proof}[Proof sketch]
(a)~$\gamma_\eta\to0$ under the assumptions. (b)~Take $\eta=1/n$; then $\snr^2\gamma_\eta^2\to0$, and a union bound over units gives failure probability at most $2/n+n\exp(-\snr^2(1-\gamma_\eta^2)/2)\to0$. With Theorem~\ref{thm:exact-lower}, this gives the threshold $\snr^2=(2+o(1))\log n$, consistent with the sharp threshold of \citet{ndaoud2022sharp}.
\end{proof}

Assignment is a per-unit decision, so it is limited by the signal each unit carries: more units sharpen the estimate of $u$ but cannot make any one unit more informative. Getting every unit right is harder as each additional unit is another chance for a mistake, so the required signal-to-noise ratio grows as $\snr^2\approx2\log n$.

\begin{proposition}[Transfer to learned progression time]
\label{prop:transfer}
Let $V$ be any additional data (calendar times, per-unit warps, label delays) such that, given the progression times, (i)~the law of $V$ is known, (ii)~it does not depend on $z$, $\delta$ or $u$, and (iii)~$V$ is independent of $z$, $u$ and the noise $\varepsilon$. Then any procedure using $(x,V)$, with or without the progression times, is a randomized procedure in the model of Definition~\ref{def:model}, so Theorems~\ref{thm:detect}(b) and~\ref{thm:exact-lower} apply to it.
\end{proposition}

\begin{proof}
A learner who sees the progression times can draw $V$ from its known conditional law and run the procedure on $(x,V)$, which has the same law as in the full model.
\end{proof}

The condition fails if label delay depends on branch membership, for instance if one subtype is detected later; labels then carry information about $z$, and the lower bounds need not transfer. When progression times are random, as under random warps, the bounds hold conditionally on them.

\paragraph{Detection without a noise model.} Theorem~\ref{thm:detect} uses the noise level: a branch is detected because it adds variance that the noise cannot explain. In real longitudinal data, each unit also deviates from the trunk in its own way, for example through its own rate of change, and these deviations persist across the unit's observations. With equal exposure, the summaries then become $y_i=z_i\nu+w_i$, where $\nu=\delta\sqrt R\,u$ and the $w_i$ are iid with an unknown law that combines noise and unit-level deviations. A branch then looks like one more way for units to differ from the trunk. It can be told apart only by its shape: it splits units into two groups, which ordinary deviations are assumed not to do. For a unit vector $v$, let $b_v=\langle v,\nu\rangle^2/\mathrm{Var}[\langle v,w_i\rangle]$ measure the branch signal along $v$, relative to all other variation.

\begin{proposition}[Detection without a noise model]
\label{prop:hetero}
Let $v$ be a unit vector independent of the $y_i$, for instance estimated from other units.
(a)~\emph{Gaussian deviations.} Let $w_i\sim \mathcal{N}(0,\Sigma)$ with $\Sigma$ unknown, and let $b=\nu^\top\Sigma^{-1}\nu$. If $b\le1$ and $nb^4\le c_0$, then for every test of the null hypothesis that the $y_i$ are iid Gaussian, with any covariance, the sum of the worst-case false-detection and missed-detection probabilities is at least $1-\frac12\sqrt{e^{c_0/6}-1}$, even when $\Sigma$ and $u$ are known.
(b)~The test that rejects when the sample excess kurtosis of $\langle v,y_i\rangle$ is below $-z_\alpha\sqrt{24/n}$, where $z_\alpha=\Phibar^{-1}(\alpha)$, has asymptotic level $\alpha$ against that null hypothesis, and its power tends to one when $n\,(b_v/(1+b_v))^4\to\infty$.
(c)~\emph{Unimodal deviations.} Suppose that, under the null hypothesis, $\langle v,y_i\rangle$ follows some unimodal law, and that, under the alternative, $\langle v,w_i\rangle$ is Gaussian. If $b_v\le1$, the alternative law of $\langle v,y_i\rangle$ is itself unimodal, so no test has power above its level, for any $n$. If $b_v>1$, that law is bimodal, and Hartigan's dip test~\citep{hartigan1985dip} at a fixed level has power tending to one.
\end{proposition}

\begin{proof}[Proof sketch]
(a)~Whitening by $\Sigma^{-1/2}$ reduces the problem to one coordinate, where the symmetric mixture with centers $\pm\sqrt b$ and unit variance is compared with $\mathcal{N}(0,1+b)$. The $\chi^2$-divergence for one unit is a series in $r=b/(1+b)$ whose first term, $r^4/6$, is of fourth order because the branch matches a Gaussian in its first three moments; it is at most $b^4/6$ for $b\le1$, so for $n$ units the divergence is at most $e^{nb^4/6}-1$. (b)~Under the null hypothesis, $\sqrt n$ times the sample excess kurtosis tends to $\mathcal{N}(0,24)$; under the alternative, the excess kurtosis is $-2b_v^2/(1+b_v)^2$. (c)~An equal mixture of two Gaussians with equal variance is unimodal exactly when its centers are at most two standard deviations apart, that is, when $b_v\le1$. The dip statistic converges to the distance from the law to the unimodal laws, which is positive for a bimodal law, while its null quantiles shrink at rate $n^{-1/2}$.
\end{proof}

Together with Theorem~\ref{thm:detect}, Proposition~\ref{prop:hetero} gives three regimes for detection, ordered by what is assumed about the units. If the noise level is known and units have no deviations of their own, the threshold is $\snr^2=\Theta(\sqrt{p/n})$, which falls with $n$. If the deviations are Gaussian, only the fourth moment separates a branch from them, and in one known direction the threshold rises from $\snr^2=\Theta(n^{-1/2})$ to $b=\Theta(n^{-1/4})$. In simulation with 100 units, the kurtosis test needs $b>1$, whereas a test that knows the noise level needs $b\approx0.25$ (Appendix~E). If the deviations are only known to be unimodal, a branch is identifiable only once it creates two modes, at $b_v>1$ for every $n$, so detection is no easier than partial assignment. With an unknown direction in $p$ dimensions, the Gaussian case becomes the search for a single non-Gaussian direction, for which statistical-query lower bounds suggest that efficient tests need many more units~\citep{diakonikolas2017statistical}; we leave the dependence on $p$ open. Section~\ref{sec:experiments} shows that real data fall in the third regime.

\section{Experiments}
\label{sec:experiments}

We test the thresholds in simulation, compare our procedures with methods that fit raw observations, and apply them to a turbofan simulator and to lineage-traced cells.

\paragraph{Simulation setup.} Observations follow Definition~\ref{def:model} with $\tau^\ast=0.5$, the linear branch weight, $\sigma=1$, a branch direction $u$ drawn uniformly from the sphere, and a smooth random trunk $\mu$. Data are generated as raw observations and reduced with Definition~\ref{def:summary}, so the experiments also check Lemma~\ref{lem:reduction}. In the main sweep, every unit has 8 observations evenly spaced on $[0,1]$ ($R\approx1.71$). We vary $n\in\{100,200,400,\dots,3200\}$, $p\in\{20,100\}$, and $\snr^2$ over 18 log-spaced values in $[0.01,40]$ together with $\snr^2=0$, with 50 replicates per setting. The detection test uses the exact $\chi^2_{np}$ null threshold at level $0.05$, and the oracle assignment rate is $\Phibar(\snr)$ (Proposition~\ref{prop:oracle}).

\begin{figure}[t]
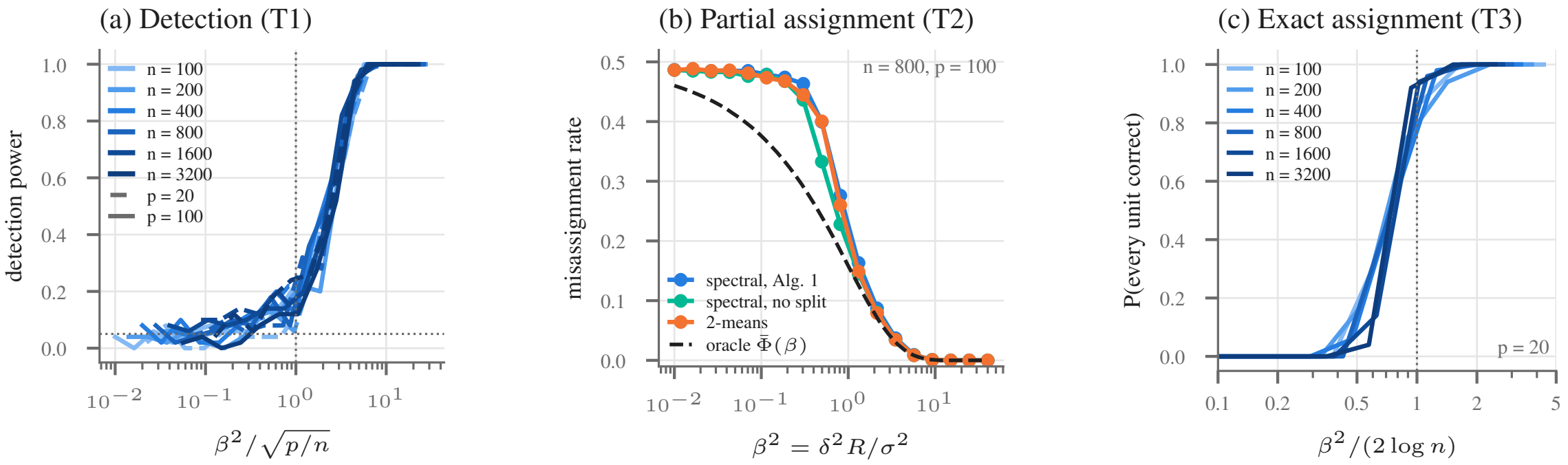

\centering
\input{figures/fig_experiments_a.pgf}\hspace{2.5em}
\input{figures/fig_experiments_b.pgf}\hspace{2.5em}
\input{figures/fig_experiments_c.pgf}
\caption{\textbf{Simulated recovery thresholds} (50 replicates per point). \textbf{(a)}~Detection power against $\snr^2/\sqrt{p/n}$ for six values of $n$ and two of $p$: all twelve curves collapse onto one, as Theorem~\ref{thm:detect} predicts. Dotted lines mark $\snr^2=\sqrt{p/n}$ and the test level $0.05$. \textbf{(b)}~Misassignment rate for $n=800$, $p=100$: Algorithm~\ref{alg:spectral}, spectral assignment without splitting, and 2-means approach the oracle $\Phibar(\snr)$ once $\snr^2\gtrsim2$. \textbf{(c)}~Probability of assigning every unit correctly against $\snr^2/(2\log n)$, for $p=20$: the transition sharpens as $n$ grows.}
\label{fig:experiments}
\end{figure}

\paragraph{Thresholds.} The detection test rejects in 4.8\% of 600 null datasets. Plotted against $\snr^2/\sqrt{p/n}$, the power curves for all twelve combinations of $n$ and $p$ collapse onto one (Figure~\ref{fig:experiments}a), and power reaches $0.5$ at $\snr^2/\sqrt{p/n}$ between $2.0$ and $2.7$. For $n=800$ and $p=100$, Algorithm~\ref{alg:spectral} misassigns 8.7\% of units at $\snr^2=2.1$ (oracle 7.2\%) and 1.0\% at $\snr^2=5.7$ (oracle 0.9\%; Figure~\ref{fig:experiments}b). The probability of assigning every unit correctly crosses $0.5$ at $\snr^2/(2\log n)$ between $0.71$ and $0.78$ for all $n$, where the oracle predicts $0.66$ to $0.77$, and the transition sharpens as $n$ grows (Figure~\ref{fig:experiments}c). The tasks also separate at a single signal level. At $n=3200$, $p=100$, and $\snr^2=0.81$, the test detects the branch in 94\% of datasets, yet one unit in five is misassigned (21\%; oracle 18\%), and exact assignment would require $\snr^2$ near $2\log n\approx16$.

\paragraph{Observation schedules.} With $n=800$, $p=100$, and eight observations per unit, as in the main sweep, schedules spread over $[0,1]$, $[0.5,1]$, and $[0.75,1]$ have exposures $1.71$, $2.86$, and $4.71$. The half-separation required for 10\% misassignment is $\delta/\sigma=1.07$, $0.84$, and $0.66$ (oracle $0.98$, $0.76$, and $0.59$). The ratio between the first and the last schedule, $1.63$, is close to the ratio $\sqrt{4.71/1.71}=1.66$ predicted by exposure alone (Appendix~M).

\begin{figure}[t]
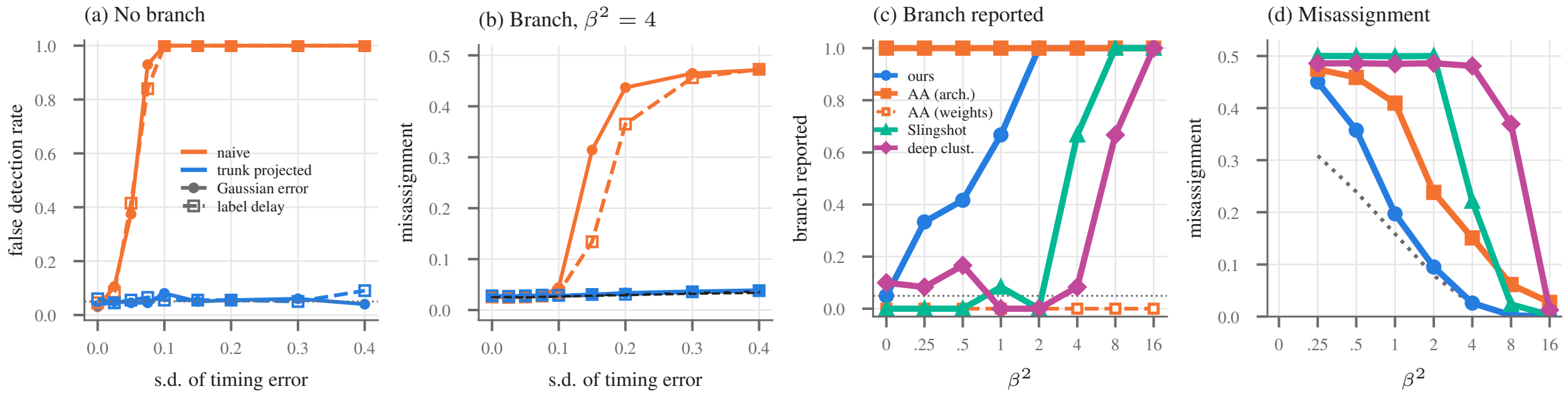

\centering
\resizebox{\textwidth}{!}{%
\input{figures/fig_robust_a.pgf}\hspace{0.05in}%
\input{figures/fig_robust_b.pgf}\hspace{0.05in}%
\input{figures/fig_robust_c.pgf}\hspace{0.05in}%
\input{figures/fig_robust_d.pgf}}
\caption{\textbf{Progression-time error and comparison with methods that fit raw observations} (simulated; $n=800$, $p=50$). \textbf{(a, b)}~Each unit's progression times are shifted by a Gaussian error (solid, filled markers) or a centered label delay (dashed, open markers); the two kinds of error give nearly identical curves. Without a branch, the naive test (orange) reads misplacement along the trunk as a branch, while the trunk-projected test (blue) stays near the 5\% level (dotted; 3.5--9\%); with a branch, the projected procedure tracks the rate predicted from the effective exposure (black). \textbf{(c, d)}~Exact progression times; 20 datasets at $\snr^2=0$ and 12 per other point. (c)~Fraction of datasets in which a branch is reported. (d)~Misassignment against the oracle rate $\Phibar(\snr)$ (dotted); a method that reports no branch is scored at $0.5$, and archetypes and lineages are grouped into two branches in the way most favorable to the baseline.}
\label{fig:robust}
\end{figure}

\paragraph{Progression-time error.} We shift each unit's progression times by a Gaussian error or by a centered Gamma label delay, with standard deviation up to $0.4$ ($n=800$, $p=50$; 200 datasets per setting without a branch and 100 with a branch at $\snr^2=4$). Without a branch, the naive test declares one in every dataset once the standard deviation reaches $0.1$, because misplacement along the trunk is read as a branch (Figure~\ref{fig:robust}a). Projecting the summaries onto the orthogonal complement of the trunk subspace keeps the false-detection rate between 3.5\% and 9\%. With a branch, naive misassignment approaches chance, while the projected procedure misassigns at most 3.9\% of units, within half a percentage point of the rate predicted from each unit's effective exposure (Figure~\ref{fig:robust}b).

\paragraph{Plug-in trunk.} 
We estimate $\mu$ by a pooled degree-4 polynomial regression of all observations on progression time, the trunk subspace as the span of its four non-constant coefficient vectors, and $\sigma^2$ from the residuals off that subspace, and we correct the test's degrees of freedom for the fitted trunk. With these estimates, the projected test rejects in 3.5--4.8\% of 400 null datasets per delay level, and misassignment changes by at most 1.2 percentage points. We use this plug-in version on real data.

\paragraph{Baselines.} We compare with three methods that choose a model's size by how well it fits the observations; their settings are given in Appendices~G--I. \emph{Archetypal analysis} (AA) chooses its number of archetypes by BIC, counting either the archetype coordinates alone or also each observation's mixture weights, and reports a branch when at least two archetypes used mainly after $\tau^\ast$ each dominate at least 5\% of units. \emph{Slingshot}~\citep{street2018slingshot} clusters the observations with a Gaussian mixture chosen by BIC and reports a branch when its tree of clusters has two or more lineages. A \emph{deep clustering} model in the style of VaDER~\citep{dejong2019vader} encodes each unit's sequence with a recurrent variational autoencoder whose latent prior is a Gaussian mixture~\citep{jiang2017vade}, and reports a branch when BIC on the latent codes selects at least two components. Each unit is assigned to its dominant late archetype, lineage, or mixture component. Unless stated otherwise, archetypes and lineages are grouped into two branches using the true labels, which favors the baselines.

On simulated data, no baseline separates ``no branch'' from ``branch'' near the threshold (Figure~\ref{fig:robust}c). With archetype-only BIC, AA reports a branch in 59 of 60 null datasets (20 each with timing-error standard deviation 0, 0.1 and 0.2); with the weight-counting BIC, it never reports a branch, even at $\snr^2=16$. Slingshot reports no branch in the 60 null datasets, but it finds one in only 1 of the 48 datasets with $\snr^2\le2$. The deep clustering model, run on the 20 null datasets with exact progression times, reports a branch in 2 of them, but it finds one in only 3 of the 48 datasets with $\snr^2\le2$ and in 8 of the 12 at $\snr^2=8$. Our test rejects in 2 of the 60 null datasets and in every dataset from $\snr^2=2$. At $\snr^2=4$, Algorithm~\ref{alg:spectral} misassigns 2.6\% of units, against 15\% for AA, 22\% for Slingshot, and 48\%, close to chance, for the deep clustering model (Figure~\ref{fig:robust}d).

\begin{table}[t]
\centering\small
\setlength{\tabcolsep}{4pt}
\begin{tabular}{@{}lcccccc@{}}
\toprule
& \multicolumn{3}{c}{C-MAPSS ($m=4$)} & \multicolumn{3}{c}{LARRY ($m=4$)}\\
\cmidrule(lr){2-4}\cmidrule(l){5-7}
Method & FD001 & FD003 & Err. & Ctrl. & All & Err.\\
\midrule
Ours & 0 & 0$^\dagger$ & 1.4 & 0 & 100 & 3.5\\
AA + BIC & 100 & 100 & 7.5 & 100 & 100 & 2.5\\
Slingshot & 45 & 90 & 11.7 & 100 & 100 & 10.2\\
Deep clustering & 90 & 100 & 10.2 & 100 & 100 & 3.4\\
\bottomrule
\end{tabular}
\caption{\textbf{Simulator and real data.} Percentage of 20 draws, with $m$ observations per unit, in which a branch is reported on data without a branch (FD001 and Ctrl. columns) and with a branch (FD003 and All columns), and misassignment (\%) against the reference labels. Misassignment is computed in every draw, whether or not a branch is reported. On FD003 at $m=4$, our test does not reach level $0.05$ (median $p=0.64$), yet Algorithm~\ref{alg:spectral} splits the engines with 1.4\% error, because without a noise model detection requires two separate modes (Proposition~\ref{prop:hetero}(c)). AA uses archetype-only BIC. Slingshot's rates are over the draws in which its fit succeeded (19 of 20 on neutrophil-fated clones). $^\dagger$At level $0.05$; at Slingshot's false-positive rate, our test detects the branch in 95\% of draws.}
\label{tab:real}
\end{table}

\paragraph{Simulator and real data.} We use two external datasets in which each unit is observed repeatedly and the branch is known (Table~\ref{tab:real}). In both datasets, the branch point is fixed in advance, progression time is not estimated from the features, and we keep $m$ random observations per unit in each of 20 draws. On these data, units deviate from the trunk in their own ways, so the $\chi^2$ test is not calibrated: on the no-branch control below, $T$ exceeds its null expectation by a factor of about three at $m=4$. The kurtosis test of Proposition~\ref{prop:hetero}(b) is not calibrated either: it reports a branch in up to 45\% of no-branch draws, because the unit-level deviations are flatter than Gaussian. These datasets, therefore, fall in the third regime, and we use the dip test of Proposition~\ref{prop:hetero}(c). The leading principal direction of the projected summaries is estimated on four fifths of the units, the remaining units are projected on it, and the dip test is applied to all held-out projections. The trunk is a degree-4 polynomial (degree 2 for LARRY, which has three time points), and the trunk subspace is its leading direction, fitted to pre-branch observations where enough are available (C-MAPSS) and to all observations otherwise (LARRY).

\emph{C-MAPSS}~\cite{saxena2008damage} is NASA's turbofan benchmark, generated by a physics-based simulator whose degradation paths, sensor noise, and engine-to-engine variation differ from our model. Set FD001 contains one fault mode and serves as a control. Set FD003 contains two fault modes (compressor and fan) but no per-engine labels, so we label each engine by the fault its sensors drift toward: engines whose drift aligns with FD001's (the compressor fault) form one branch (cosine at least $0.74$, 56 engines), and the rest the other (cosine at most $0.03$, 44 engines). The units are the 100 engines of each set, progression time is the fraction of life, and $\tau^\ast=0.5$. The fraction of life requires each engine's failure time, which this benchmark provides. The reference labels, being defined by a direction, may favor a linear assigner, but the separation is clear: with all cycles, Algorithm~\ref{alg:spectral} matches them exactly, and our test gives $p\le0.001$ on FD003 and a median $p\ge0.45$ on FD001, for every $\tau^\ast$ between $0.3$ and $0.8$. Our test never reports a branch in FD001, whereas AA reports one in every draw, Slingshot in 35--45\% of draws for $m\le6$, and the deep clustering model reports one in at least 90\% of draws for each $m$ it was run with (4, 8 and 24). At level $0.05$, our test detects the FD003 branch in 60\% of draws at $m=8$ and in all draws from $m=12$. Its $p$-values separate FD003 from FD001 with an area
under the ROC curve of $0.89$ at $m=4$ and $1.00$
from $m=8$. At Slingshot's false-positive rate, our test is at least as sensitive as Slingshot for every $m$ except $m=6$, where it detects the branch in 95\% of draws against 100\%. Algorithm~\ref{alg:spectral} is at least as accurate as every other method for $m\le12$.

\emph{LARRY}~\citep{weinreb2020lineage} follows barcoded blood progenitors in culture. Each clone is a unit, and its cells, sampled on days 2, 4, and 6, are its observations, described by 30 principal components of gene expression. Progression time is the sampling day rescaled to $[0,1]$, and the branch point is day 2. The reference label is the clone's fate, neutrophil (836 clones) or monocyte (787 clones). With all cells, our test detects the branch ($p<10^{-4}$) and Algorithm~\ref{alg:spectral} misassigns 0.6\% of clones. On neutrophil-fated clones alone, our test reports no branch in any draw, whereas AA, Slingshot and the deep clustering model report one in 94--100\% of draws. Given that a branch exists, AA assigns slightly better for $m\ge4$, even when its archetypes are grouped without labels (2.0\% against 3.5\% at $m=4$, 1.3\% against 3.2\% at $m=6$), but slightly worse for $m=2$ (7.7\% against 5.9\%). The deep clustering model also assigns slightly better (4.9\%, 3.4\% and 3.0\% for $m=2,4,6$, against 5.9\%, 3.5\% and 3.2\%). Both thus assign within two points of Algorithm~\ref{alg:spectral}, but only our test reports no branch on the control. Because the fate labels derive from the cell-type annotation of the same cells, we repeated the analysis with undifferentiated cells only. Our test then detects no branch, but Algorithm~\ref{alg:spectral} still misassigns only 28\% of clones, consistent with the partial-assignment regime and with the finding of~\citet{weinreb2020lineage} that early state predicts fate only in part.

\section{Related Work and Discussion}
\label{sec:related}

\textbf{Learning structure from longitudinal data.} Methods for longitudinal data fix a form of heterogeneity and fit it: latent classes of trajectories~\citep{muthen1999finite}, subtypes and sub-trajectories along a disease time axis~\citep{schiratti2015mixed,young2018sustain,viani2025dpmost}, failure modes from degradation paths~\citep{fu2024degradation}, clusters of trajectories learned by recurrent networks~\citep{dejong2019vader}, and lineage trees~\citep{street2018slingshot,wolf2019paga}. Each assumes a structure and reports the best fit, but none says how much data is needed before that structure can be told apart from a single course.

\textbf{Archetypal analysis.} Archetypal analysis represents each observation as a convex combination of a few extreme points~\citep{cutler1994archetypal,morup2012archetypal}, with consistency results for the archetypes~\citep{osting2021consistency}. Archetypes are interpretable as pure types, and they are used widely~\citep{alcacer2025survey}: in gene expression, where vertices correspond to biological tasks~\citep{hart2015inferring}, and in time series, where they segment human motion~\citep{fotiadou2017temporal}. In these uses the archetypes are fixed; none models a population whose archetypes appear only after a point in time.

\textbf{Discussion.} In branching archetypal analysis, the trunk and branch endpoints are archetypes, and progression time orders the mixing. Each branch keeps an interpretable end state, and the order in which units diverge is respected. With one archetype per branch, its least-squares fit reduces to a two-group problem on the matched-filter summaries (Section~\ref{sec:results}), which makes learnability analyzable. In practice, a learned branch should be tested before units are assigned to it, and the test should be calibrated against how units vary, not only against measurement noise; otherwise, methods that fit the observations report branches that are not there. Achievability with learned progression time remains open.

\bibliographystyle{plainnat}
\bibliography{refs}

@misc{alcacer2025archetypes,
  author       = {Alcacer, Aleix and Wang, Zanchenling},
  title        = {archetypes: A scikit-learn compatible {P}ython package for archetypal analysis},
  howpublished = {\url{https://github.com/aleixalcacer/archetypes}},
  note         = {Version 0.12.2},
  year         = {2025}
}

@misc{moss2024pyslingshot,
  author       = {Moss, Jacob},
  title        = {pyslingshot: {P}ython implementation of the {S}lingshot pseudotime inference method},
  howpublished = {\url{https://github.com/mossjacob/pyslingshot}},
  note         = {Version 0.2.0},
  year         = {2024}
}

@inproceedings{saxena2008damage,
  author    = {Saxena, Abhinav and Goebel, Kai and Simon, Don and Eklund, Neil},
  title     = {Damage Propagation Modeling for Aircraft Engine Run-to-Failure Simulation},
  booktitle = {International Conference on Prognostics and Health Management (PHM)},
  year      = {2008}
}

@article{muthen1999finite,
  author  = {Muth{\'e}n, Bengt and Shedden, Kerby},
  title   = {Finite Mixture Modeling with Mixture Outcomes Using the {EM} Algorithm},
  journal = {Biometrics},
  volume  = {55},
  number  = {2},
  pages   = {463--469},
  year    = {1999}
}

@misc{fu2024degradation,
  author       = {Fu, Ying and Huh, Ye Kwon and Liu, Kaibo},
  title        = {Degradation Modeling and Prognostic Analysis Under Unknown Failure Modes},
  howpublished = {arXiv:2402.19294},
  year         = {2024}
}

@article{weinreb2020lineage,
  author  = {Weinreb, Caleb and Rodriguez-Fraticelli, Alejo and Camargo, Fernando D. and Klein, Allon M.},
  title   = {Lineage tracing on transcriptional landscapes links state to fate during differentiation},
  journal = {Science},
  volume  = {367},
  number  = {6479},
  pages   = {eaaw3381},
  year    = {2020}
}

@article{hartigan1985dip,
  author  = {Hartigan, J. A. and Hartigan, P. M.},
  title   = {The Dip Test of Unimodality},
  journal = {The Annals of Statistics},
  volume  = {13},
  number  = {1},
  pages   = {70--84},
  year    = {1985}
}

@inproceedings{diakonikolas2017statistical,
  author    = {Diakonikolas, Ilias and Kane, Daniel M. and Stewart, Alistair},
  title     = {Statistical Query Lower Bounds for Robust Estimation of High-Dimensional {G}aussians and {G}aussian Mixtures},
  booktitle = {IEEE Symposium on Foundations of Computer Science (FOCS)},
  pages     = {73--84},
  year      = {2017}
}

@article{cutler1994archetypal,
  author  = {Cutler, Adele and Breiman, Leo},
  title   = {Archetypal Analysis},
  journal = {Technometrics},
  volume  = {36},
  number  = {4},
  pages   = {338--347},
  year    = {1994}
}

@article{morup2012archetypal,
  author  = {M{\o}rup, Morten and Hansen, Lars Kai},
  title   = {Archetypal Analysis for Machine Learning and Data Mining},
  journal = {Neurocomputing},
  volume  = {80},
  pages   = {54--63},
  year    = {2012}
}

@article{osting2021consistency,
  author  = {Osting, Braxton and Wang, Dong and Xu, Yiming and Zosso, Dominique},
  title   = {Consistency of Archetypal Analysis},
  journal = {SIAM Journal on Mathematics of Data Science},
  volume  = {3},
  number  = {1},
  pages   = {1--30},
  year    = {2021}
}

@inproceedings{schiratti2015mixed,
  author    = {Schiratti, Jean-Baptiste and Allassonni{\`e}re, St{\'e}phanie and Colliot, Olivier and Durrleman, Stanley},
  title     = {Learning Spatiotemporal Trajectories from Manifold-Valued Longitudinal Data},
  booktitle = {Advances in Neural Information Processing Systems},
  year      = {2015}
}

@article{young2018sustain,
  author  = {Young, Alexandra L. and Marinescu, Razvan V. and Oxtoby, Neil P. and others},
  title   = {Uncovering the Heterogeneity and Temporal Complexity of Neurodegenerative Diseases with Subtype and Stage Inference},
  journal = {Nature Communications},
  volume  = {9},
  pages   = {4273},
  year    = {2018}
}

@article{viani2025dpmost,
  author  = {Viani, Alessandro and Custo, Anna and d'Angremont, Emile and Garibotto, Valentina and Frisoni, Giovanni B. and Gutman, Boris A. and Lorenzi, Marco},
  title   = {Disease Progression Modeling and Stratification for Detecting Sub-trajectories in the Natural History of Pathologies},
  journal = {Imaging Neuroscience},
  volume  = {3},
  year    = {2025}
}

@article{street2018slingshot,
  author  = {Street, Kelly and Risso, Davide and Fletcher, Russell B. and Das, Diya and Ngai, John and Yosef, Nir and Purdom, Elizabeth and Dudoit, Sandrine},
  title   = {Slingshot: Cell Lineage and Pseudotime Inference for Single-Cell Transcriptomics},
  journal = {BMC Genomics},
  volume  = {19},
  pages   = {477},
  year    = {2018}
}

@article{wolf2019paga,
  author  = {Wolf, F. Alexander and Hamey, Fiona K. and Plass, Mireya and Solana, Jordi and Dahlin, Joakim S. and G{\"o}ttgens, Berthold and Rajewsky, Nikolaus and Simon, Lukas and Theis, Fabian J.},
  title   = {{PAGA}: Graph Abstraction Reconciles Clustering with Trajectory Inference through a Topology Preserving Map of Single Cells},
  journal = {Genome Biology},
  volume  = {20},
  pages   = {59},
  year    = {2019}
}

@article{ndaoud2022sharp,
  author  = {Ndaoud, Mohamed},
  title   = {Sharp Optimal Recovery in the Two Component {G}aussian Mixture Model},
  journal = {Annals of Statistics},
  volume  = {50},
  number  = {4},
  pages   = {2096--2126},
  year    = {2022}
}

@article{lu2016lloyd,
  author  = {Lu, Yu and Zhou, Harrison H.},
  title   = {Statistical and Computational Guarantees of {L}loyd's Algorithm and its Variants},
  journal = {arXiv preprint arXiv:1612.02099},
  year    = {2016}
}

@article{banks2018information,
  author  = {Banks, Jess and Moore, Cristopher and Vershynin, Roman and Verzelen, Nicolas and Xu, Jiaming},
  title   = {Information-Theoretic Bounds and Phase Transitions in Clustering, Sparse {PCA}, and Submatrix Localization},
  journal = {IEEE Transactions on Information Theory},
  volume  = {64},
  number  = {7},
  pages   = {4872--4894},
  year    = {2018}
}

@article{baik2005phase,
  author  = {Baik, Jinho and Ben Arous, G{\'e}rard and P{\'e}ch{\'e}, Sandrine},
  title   = {Phase Transition of the Largest Eigenvalue for Nonnull Complex Sample Covariance Matrices},
  journal = {Annals of Probability},
  volume  = {33},
  number  = {5},
  pages   = {1643--1697},
  year    = {2005}
}

@book{ingster2003nonparametric,
  author    = {Ingster, Yuri I. and Suslina, Irina A.},
  title     = {Nonparametric Goodness-of-Fit Testing Under {G}aussian Models},
  series    = {Lecture Notes in Statistics},
  volume    = {169},
  publisher = {Springer},
  year      = {2003}
}

@book{tsybakov2009introduction,
  author    = {Tsybakov, Alexandre B.},
  title     = {Introduction to Nonparametric Estimation},
  publisher = {Springer},
  year      = {2009}
}

@article{yu2015useful,
  author  = {Yu, Yi and Wang, Tengyao and Samworth, Richard J.},
  title   = {A Useful Variant of the {D}avis--{K}ahan Theorem for Statisticians},
  journal = {Biometrika},
  volume  = {102},
  number  = {2},
  pages   = {315--323},
  year    = {2015}
}

@book{vershynin2018high,
  author    = {Vershynin, Roman},
  title     = {High-Dimensional Probability: An Introduction with Applications in Data Science},
  publisher = {Cambridge University Press},
  year      = {2018}
}

@inproceedings{ding2004kmeans,
  author    = {Ding, Chris and He, Xiaofeng},
  title     = {K-means clustering via principal component analysis},
  booktitle = {Proceedings of the 21st International Conference on Machine Learning (ICML)},
  pages     = {225--232},
  year      = {2004}
}

@article{dejong2019vader,
  author  = {de Jong, Johann and Emon, Mohammad Asif and Wu, Ping and Karki, Reagon and Sood, Meemansa and Godard, Patrice and Ahmad, Ashar and Vrooman, Henri and Hofmann-Apitius, Martin and Fr{\"o}hlich, Holger},
  title   = {Deep learning for clustering of multivariate clinical patient trajectories with missing values},
  journal = {GigaScience},
  volume  = {8},
  number  = {11},
  pages   = {giz134},
  year    = {2019}
}

@inproceedings{jiang2017vade,
  author    = {Jiang, Zhuxi and Zheng, Yin and Tan, Huachun and Tang, Bangsheng and Zhou, Hanning},
  title     = {Variational deep embedding: An unsupervised and generative approach to clustering},
  booktitle = {Proceedings of the 26th International Joint Conference on Artificial Intelligence (IJCAI)},
  pages     = {1965--1972},
  year      = {2017}
}

@article{hart2015inferring,
  author  = {Hart, Yuval and Sheftel, Hila and Hausser, Jean and Szekely, Pablo and Ben-Moshe, Noa Bossel and Korem, Yael and Tendler, Avichai and Mayo, Avraham E. and Alon, Uri},
  title   = {Inferring biological tasks using {P}areto analysis of high-dimensional data},
  journal = {Nature Methods},
  volume  = {12},
  number  = {3},
  pages   = {233--235},
  year    = {2015}
}

@inproceedings{fotiadou2017temporal,
  author    = {Fotiadou, Eftychia and Panagakis, Yannis and Pantic, Maja},
  title     = {Temporal archetypal analysis for action segmentation},
  booktitle = {Proceedings of the 12th IEEE International Conference on Automatic Face and Gesture Recognition (FG)},
  year      = {2017}
}

@misc{alcacer2025survey,
  author       = {Alcacer, Aleix and Epifanio, Irene and Mair, Sebastian and M{\o}rup, Morten},
  title        = {A survey on archetypal analysis},
  howpublished = {arXiv:2504.12392},
  year         = {2025}
}

\clearpage
\appendix
\begin{center}
    \Large\textbf{Supplemental Material}
\end{center}
The appendices contain the proofs of the results and the details of the experiments. Appendices~A--E prove the results of Section~3: Lemma~3 (Appendix~A), Theorem~4 (Appendix~B), Proposition~5, Theorems~6 and~7 and Corollary~8 (Appendix~C), Proposition~9 (Appendix~D), and Proposition~10 (Appendix~E). Appendix~F shows that the least-squares fit of branching archetypal analysis reduces to Algorithm~1. Appendices~G, H and~I describe the archetypal analysis, Slingshot and deep clustering baselines. Appendix~J treats learned progression time, Appendix~K collects further remarks and extensions, Appendix~L treats the notch depth of Figure~1, and Appendix~M gives the figure for the observation schedules.

Lemmas and remarks in the appendices are numbered by appendix letter. Notation follows Section~2, with the following additions. We write $\angle(a,b)\in[0,\pi/2]$ for the angle between the lines spanned by nonzero vectors $a$ and $b$, and $\phi$ for the standard normal density. For distributions $P$ and $Q$, we write $\TV(P,Q)$ for the total variation distance and $\chi^2(Q\|P)=\E_P[(dQ/dP)^2]-1$ for the chi-square divergence.

\section{Proof of Lemma~3}

Write $r_{ij}=x_{ij}-\mu(\tau_{ij})$ and $\rho_{ij}=\rho(\tau_{ij})$. Substituting~(1), $y_i=z_i\delta R_i^{-1/2}\sum_j\rho_{ij}^2\,u+\sigma\xi_i$ with $\xi_i=R_i^{-1/2}\sum_j\rho_{ij}\varepsilon_{ij}$. The first term is $z_i\delta\sqrt{R_i}\,u$. Since $\sum_j\rho_{ij}^2/R_i=1$, $\xi_i\sim \mathcal{N}(0,I_p)$, and the $\xi_i$ are independent across units. For sufficiency, the log-likelihood of all observations given $(z,\delta,u)$ is
\begin{align*}
&-\frac{1}{2\sigma^2}\sum_{i,j}\|r_{ij}-z_i\delta\rho_{ij}u\|^2+\text{const}\\
&\quad=-\frac{1}{2\sigma^2}\sum_{i,j}\|r_{ij}\|^2\\
&\qquad+\sum_i\Big(\frac{z_i\delta\sqrt{R_i}}{\sigma^2}\langle u,y_i\rangle-\frac{\delta^2R_i}{2\sigma^2}\Big)+\text{const}.
\end{align*}
The first term does not depend on the parameters, so the factorization theorem gives sufficiency. A unit with $R_i=0$ contributes only to the parameter-free term. 

For the second reading in Section~3, take any weights $w_j$ and form $\sum_jw_jr_{ij}=z_i\delta(\sum_jw_j\rho_{ij})u+\sigma\sum_jw_j\varepsilon_{ij}$. The signal is a vector along $u$ of length $\delta|\sum_jw_j\rho_{ij}|$, and the noise has variance $\sigma^2\sum_jw_j^2$ in each direction, so the squared signal-to-noise ratio is $(\delta^2/\sigma^2)(\sum_jw_j\rho_{ij})^2/\sum_jw_j^2$. By Cauchy--Schwarz, this is at most $\delta^2R_i/\sigma^2=\snr_i^2$, with equality exactly when $w_j\propto\rho_{ij}$. Each observation is then weighted by how far the unit has moved onto its branch, and observations before the branch point receive no weight. Sufficiency extends this optimality from linear summaries to all statistics.

For the third reading, given $z_i=\pm1$, $y_i\sim \mathcal{N}(\pm\delta\sqrt{R_i}\,u,\sigma^2I_p)$. Two Gaussian laws with common covariance $\Sigma$ and means $a$ and $b$ have Kullback--Leibler divergence $\frac12(a-b)^\top\Sigma^{-1}(a-b)$, which here is $\|2\delta\sqrt{R_i}\,u\|^2/(2\sigma^2)=2\snr_i^2$. This measures how well the two branches can be told apart from the unit's data. Because $y_i$ is sufficient, the divergence between the two laws of all of unit $i$'s observations is the same. Computed one observation at a time, it is the sum of contributions $2\delta^2\rho_{ij}^2/\sigma^2$, which is why an observation at $\rho=1$ is worth four at $\rho=\frac12$. \qed

\section{Proof of Theorem~4}

\paragraph{Part (a).} Write $\E_0,\Var_0,\P_0$ for expectation, variance and probability under $P_0$, and $\E_1,\Var_1,\P_1$ for the same under $P_{\delta,u}$ with $\delta>0$. For one unit, $\|y_i\|^2=\delta^2R+2z_i\delta\sqrt R\,\sigma\langle u,\xi_i\rangle+\sigma^2\|\xi_i\|^2$. The cross term has mean zero and is uncorrelated with $\|\xi_i\|^2$ by symmetry, so
\[
\E[\|y_i\|^2]-p\sigma^2=\sigma^2\snr^2,\qquad \Var[\|y_i\|^2]=\sigma^4(4\snr^2+2p).
\]
Under $\Hyp_0$, $\E_0[T]=0$ and $\Var_0[T]=2np\sigma^4$. With threshold $t_\alpha=\sigma^2\sqrt{4np/\alpha}$, Chebyshev's inequality gives $\P_0(T>t_\alpha)\le\Var_0[T]/t_\alpha^2=\alpha/2$.

Under $\Hyp_1$, $\E_1[T]=n\sigma^2\snr^2$ and $\Var_1[T]=n\sigma^4(4\snr^2+2p)$. Chebyshev's inequality gives $\P_1(T\le t_\alpha)\le\alpha/2$ whenever $\E_1[T]-t_\alpha\ge\sqrt{2\Var_1[T]/\alpha}$. Dividing by $n\sigma^2$, this holds when
\[
\snr^2\ \ge\ 2\sqrt{\frac{p}{n\alpha}}+\sqrt{\frac{8\snr^2+4p}{n\alpha}}.
\]
As $\sqrt{a+b}\le\sqrt a+\sqrt b$, the right-hand side is at most $4\sqrt{p/(n\alpha)}+\snr\sqrt{8/(n\alpha)}$. The first term is at most $\snr^2/2$ by assumption. The second is at most $\snr^2/2$ when $\snr^2\ge32/(n\alpha)$, which follows from the assumption because $8\sqrt{p/(n\alpha)}\ge32/(n\alpha)$ whenever $pn\alpha\ge16$. \qed

\paragraph{Part (b).} The converse uses a moment bound for the squared inner product of independent uniform unit vectors.

\begin{alemma}
\label{lem:beta}
Let $u,u'$ be independent and uniform on $S^{p-1}$, and $q=\langle u,u'\rangle$. For $0\le\lambda<p/2$,
\[
\E[e^{\lambda q^2}]\ \le\ \Big(1-\frac{2\lambda}{p}\Big)^{-1/2}.
\]
\end{alemma}

\begin{proof}
For $p\ge2$, $q^2\sim\mathrm{Beta}\big(\tfrac12,\tfrac{p-1}{2}\big)$, whose moment generating function is the confluent hypergeometric series
\[
\E[e^{\lambda q^2}]=\sum_{k\ge0}\frac{(1/2)_k}{(p/2)_k}\frac{\lambda^k}{k!},
\]
where $(a)_k=a(a+1)\cdots(a+k-1)$. The right-hand side of the lemma has the series
\[
\Big(1-\frac{2\lambda}{p}\Big)^{-1/2}=\sum_{k\ge0}(1/2)_k\Big(\frac2p\Big)^k\frac{\lambda^k}{k!}.
\]
Since $(p/2)_k\ge(p/2)^k$, the first series is dominated term by term by the second. For $p=1$, $q^2=1$ and $e^\lambda\le(1-2\lambda)^{-1/2}$ for $0\le\lambda<1/2$.
\end{proof}

Place the uniform prior on $u$ and let $\bar P_1=\E_u[P_{\delta,u}]$ be the resulting mixture. For any test, $\sup_uP_{\delta,u}(\psi=0)\ge\bar P_1(\psi=0)$, and $P_0(\psi=1)+\bar P_1(\psi=0)\ge1-\TV(P_0,\bar P_1)$. By Cauchy--Schwarz,
\[
\TV(P_0,\bar P_1)\le\tfrac12\sqrt{\chi^2(\bar P_1\|P_0)};
\]
see~\citet[Ch.~2]{tsybakov2009introduction}.

Let $\nu=\delta\sqrt R\,u$ and $\nu'=\delta\sqrt R\,u'$, and let $z,z'$ be independent uniform signs. For one unit with summary $y\in\R^p$, the likelihood ratio of $P_{\delta,u}$ to $P_0$ is $L(u)=\E_z\big[\exp\big(z\langle\nu,y\rangle/\sigma^2-\|\nu\|^2/(2\sigma^2)\big)\big]$. Using $\E_0[e^{\langle a,y\rangle/\sigma^2}]=e^{\|a\|^2/(2\sigma^2)}$ for $a\in\R^p$,
\begin{align*}
\E_0[L(u)L(u')]&=\E_{z,z'}\big[\exp\big(zz'\langle\nu,\nu'\rangle/\sigma^2\big)\big]\\
&=\cosh(\snr^2 q),\qquad q=\langle u,u'\rangle.
\end{align*}
Units are independent, so with $u,u'$ independent copies from the prior,
\begin{align*}
1+\chi^2(\bar P_1\|P_0)&=\E_{u,u'}\big[\cosh(\snr^2q)^n\big]\\
&\le\E_{u,u'}\big[\exp\big(n\snr^4q^2/2\big)\big]\\
&\le\Big(1-\frac{n\snr^4}{p}\Big)^{-1/2},
\end{align*}
using $\cosh s\le e^{s^2/2}$ and Lemma~\ref{lem:beta} with $\lambda=n\snr^4/2$. Under the assumption, $n\snr^4\le c_0p$ with $c_0\le\frac12$. The function $s\mapsto(1-s)^{-1/2}-1$ is convex, equals $0$ at $s=0$ and is below $\tfrac12$ at $s=\tfrac12$, so it is at most $s$ on $[0,\tfrac12]$. Hence $\chi^2\le c_0$ and $\TV\le\sqrt{c_0}/2$. \qed

\begin{aremark}[Unknown noise level]
\label{rem:sigma}
The test in Theorem~4(a) uses $\sigma$. Observations before the branch point have $\rho=0$ and carry no branch signal, so they estimate $\sigma^2$. With $N_0$ such observations, the plug-in estimate shifts $T$ by a quantity of standard deviation about $n\sigma^2\sqrt{2p/N_0}$, compared with the null standard deviation $\sigma^2\sqrt{2np}$. The ratio of the two is $\sqrt{n/N_0}$, so $N_0\gtrsim n$ pre-branch observations, roughly one per unit, change only the constants.
\end{aremark}

\section{Proofs for assignment}

\paragraph{Proposition~5.} Fix $u$ and $\delta$, which the estimator knows, and write $\nu=\delta\sqrt R\,u$. The error probability is taken over the label $z_i$, uniform on $\{\pm1\}$, and the noise. The Bayes rule, which picks the label with the larger posterior probability, minimizes it. Given $u$ and $\delta$, the other units are independent of $z_i$, and $y_i$ is sufficient for $z_i$ by Lemma~3, so the posterior depends on $y_i$ alone. Since $y_i\mid z_i\sim\mathcal{N}(z_i\nu,\sigma^2I_p)$ and the two labels are equally likely a priori,
$
\log\frac{\P(z_i=1\mid y_i)}{\P(z_i=-1\mid y_i)}=\frac{2\delta\sqrt R}{\sigma^2}\langle u,y_i\rangle
$.
The factor $2\delta\sqrt R/\sigma^2$ is positive, so the Bayes rule is $\sign\langle y_i,u\rangle$. For its error, $\langle y_i,u\rangle=z_i\delta\sqrt R+\sigma g$ with $g=\langle\xi_i,u\rangle$. Since $\xi_i\sim\mathcal{N}(0,I_p)$ and $\|u\|=1$, $g\sim\mathcal{N}(0,1)$. If $z_i=1$, the rule errs when $g<-\delta\sqrt R/\sigma=-\snr$, which has probability $\Phi(-\snr)=\Phibar(\snr)$. By symmetry, the same holds for $z_i=-1$. \qed

\paragraph{Theorem~6.} The map $(u,z)\mapsto(-u,-z)$ preserves the prior and leaves every $y_i$ unchanged, so $\P(\hat z=-z)=\P(\hat z=z)$ and $\P(\hat z\in\{z,-z\})\le2\P(\hat z=z)$. An estimator that also observes $u$ can only do better:
\begin{align*}
\P(\hat z=z)&\le\E\Big[\max_{s\in\{\pm1\}^n}\P(z=s\mid y,u)\Big]\\
&=\E\Big[\prod_{i=1}^n\max_{\pm}\P(z_i=\pm1\mid y_i,u)\Big]\\
&=\big(1-\Phibar(\snr)\big)^n\ \le\ e^{-n\Phibar(\snr)},
\end{align*}
using conditional independence of the labels given $(y,u)$ and Proposition~5. Hence $\P(\hat z\in\{z,-z\})\to0$ whenever $n\Phibar(\snr)\to\infty$. For the consequence, Mills' ratio gives $\Phibar(\snr)\ge\frac{\snr}{1+\snr^2}\phi(\snr)$. With $\snr^2=(2-c_1)\log n$, $n\Phibar(\snr)\gtrsim n^{c_1/2}/\sqrt{\log n}\to\infty$, and $\Phibar$ is decreasing, so the bound holds for all smaller $\snr$. The worst case over $u$ is at least the average over the prior. \qed

\paragraph{Theorem~7.} We first bound the error of the sample second-moment matrix.

\begin{alemma}[Covariance concentration]
\label{lem:cov}
Let $\Sigma=\E[y_iy_i^\top]=\sigma^2(I_p+\snr^2uu^\top)$, let $\mathcal I$ be a set of $n/2$ units, and let $\hat\Sigma_{\mathcal I}=\frac2n\sum_{i\in\mathcal I}y_iy_i^\top$. There is an absolute constant $C$ such that, with probability at least $1-\eta$, $\|\hat\Sigma_{\mathcal I}-\Sigma\|\le C\sigma^2(1+\snr^2)\,r_\eta$, with $r_\eta$ as in Theorem~7.
\end{alemma}

\begin{proof}
Write $\|X\|_{\psi_2}=\inf\{t>0:\E[e^{X^2/t^2}]\le2\}$ for the sub-Gaussian norm. For any unit vector $w$, $\langle y_i,w\rangle=z_i\delta\sqrt R\langle u,w\rangle+\sigma\langle\xi_i,w\rangle$. The first term is bounded by $\delta\sqrt R|\langle u,w\rangle|$, and the second is $\mathcal{N}(0,\sigma^2)$. By the triangle inequality for $\|\cdot\|_{\psi_2}$, there is an absolute constant $C'$ such that
\[
\big\|\langle y_i,w\rangle\big\|_{\psi_2}\ \le\ C'\big(\delta^2R\langle u,w\rangle^2+\sigma^2\big)^{1/2}=C'\big(\E[\langle y_i,w\rangle^2]\big)^{1/2}.
\]
Covariance estimation for vectors satisfying this condition~\citep[Sec.~4.7]{vershynin2018high} then gives the bound with $\|\Sigma\|=\sigma^2(1+\snr^2)$.
\end{proof}

The two largest eigenvalues of $\Sigma$ are $\sigma^2(1+\snr^2)$ and $\sigma^2$, so the eigengap is $\sigma^2\snr^2$. By the Davis--Kahan theorem in the form of \citet[Thm.~1]{yu2015useful} and Lemma~\ref{lem:cov}, on an event of probability at least $1-\eta$,
\[
\sin\angle(\hat u_k,u)\le\frac{2\|\hat\Sigma_{\mathcal I_k}-\Sigma\|}{\sigma^2\snr^2}\le\gamma_\eta.
\]
Work on the intersection of these events for $k=1,2$. Then $|\langle\hat u_k,u\rangle|\ge\sqrt{1-\gamma_\eta^2}>1/\sqrt2$, so each $\hat u_k$ is within $45^\circ$ of $u$ or of $-u$. The sign convention $\langle\hat u_1,\hat u_2\rangle\ge0$ therefore makes $\zeta:=\sign\langle\hat u_1,u\rangle=\sign\langle\hat u_2,u\rangle$.

Take $i\in\mathcal I_2$. Since $\hat u_1$ depends only on $\mathcal I_1$, it is independent of $(z_i,\xi_i)$, and
\[
\langle y_i,\hat u_1\rangle=z_i\delta\sqrt R\langle u,\hat u_1\rangle+\sigma g_i,\qquad g_i\sim \mathcal{N}(0,1).
\]
Hence $\P(\hat z_i\ne\zeta z_i\mid\hat u_1)=\Phibar\big(\snr|\langle u,\hat u_1\rangle|\big)\le\Phibar\big(\snr\sqrt{1-\gamma_\eta^2}\big)$. The same holds for $\mathcal I_1$ with $\hat u_2$. Bounding the misassignment rate by the fraction of disagreements with $\zeta z$ and averaging gives the claim. \qed

\paragraph{Corollary~8 (sketch).} (a) Under the assumptions, $\gamma_\eta\to0$ for fixed $\eta$. (b) Take $\eta=1/n$. Given $\hat u_1,\hat u_2$, errors are independent across units, so a union bound gives $\P(\text{some error})\le2/n+n\Phibar(\snr\sqrt{1-\gamma_\eta^2})$. For $\snr^2$ of order $\log n$, $\gamma_\eta^2=O((p+\log n)/n)$ and $\snr^2\gamma_\eta^2\to0$ when $p\log n=o(n)$ (and $\log^2n=o(n)$). Then $n\Phibar(\snr\sqrt{1-\gamma_\eta^2})\le n\exp(-\snr^2(1-\gamma_\eta^2)/2)\to0$. For larger $\snr$, $\gamma_\eta$ decreases and the bound improves. \qed

\section{Proof of Proposition~9}

This is the standard randomization argument; we give it for completeness. Let $\tau$ denote all progression times. Under Definition~1, $x$ is a function of $\tau$, $z$, $u$ and $\varepsilon$, for fixed $\mu$, $\delta$ and $\sigma$. By assumption, $V$ is independent of $(z,u,\varepsilon)$ given $\tau$, with a known law $Q(\cdot\mid\tau)$ that does not depend on $z$, $\delta$ or $u$. Hence, for every $(z,\delta,u)$, $x$ and $V$ are conditionally independent given $\tau$, and the joint law of $(x,V)$ given $\tau$ is the model's law of $x$ times $Q(\cdot\mid\tau)$.

A learner in the model of Definition~1 observes $x$ and $\tau$. It draws $\tilde V\sim Q(\cdot\mid\tau)$ independently of $x$ and runs the procedure on $(x,\tilde V)$. By the factorization, $(x,\tilde V)$ has the same law as $(x,V)$ for every $(z,\delta,u)$, so this learner has the same error probabilities as the procedure, for every parameter value. It is a randomized procedure in the original model, with randomization $\tilde V$.

The lower bounds extend to randomized procedures. For each fixed value of the randomization, the procedure is deterministic, so the two error probabilities in Theorem~4(b) sum to at least $1-\sqrt{c_0}/2$, and the probability of exact assignment in Theorem~6 obeys the bound there. Averaging over the randomization preserves both bounds. \qed

\section{Proof of Proposition~10}

\paragraph{(a)} The worst-case sum of the two error probabilities of any test is at least $1-\TV(P_0^n,P_1^n)\ge1-\frac12\sqrt{\chi^2(P_1^n\|P_0^n)}$, where $P_1$ is the mixture $\frac12\mathcal{N}(\nu,\Sigma)+\frac12\mathcal{N}(-\nu,\Sigma)$ and $P_0=\mathcal{N}(0,\Sigma+\nu\nu^\top)$ belongs to the null hypothesis. Both distributions are mapped by $y\mapsto\Sigma^{-1/2}y$ to the same pair with $\Sigma=I$ and $\nu$ replaced by $\Sigma^{-1/2}\nu$, whose squared norm is $b$. After a rotation, the first coordinate is $\frac12\mathcal{N}(\sqrt b,1)+\frac12\mathcal{N}(-\sqrt b,1)$ against $\mathcal{N}(0,1+b)$, and the remaining coordinates are standard Gaussian and independent of it under both distributions, so they do not change the divergence. Writing $\phi_{m,s^2}$ for the normal density and computing the Gaussian integrals $\int\phi_{m,1}\phi_{m',1}/\phi_{0,1+b}$ gives, for one unit,
\[
1+\chi^2_1=\frac{(1+b)\,e^{-b}}{2\sqrt{1+2b}}\Big(1+e^{2b(1+b)/(1+2b)}\Big)=1+\frac{b^4}{6}-\frac{2b^5}{3}+O(b^6).
\]
To bound it, we expand in Hermite polynomials. Let $\omega=1+b$ and $r=b/(1+b)$, so that $b\le1$ means $r\le\frac12$. The normalized Hermite polynomials $\mathrm{He}_k(x/\sqrt\omega)/\sqrt{k!}$ are orthonormal under $\mathcal{N}(0,\omega)$, so
\[
\chi^2_1=\sum_{k\ge1}\frac{\big(\E[\mathrm{He}_k(X/\sqrt\omega)]\big)^2}{k!},\qquad X=\varepsilon\sqrt b+G,
\]
with $\varepsilon$ a uniform sign and $G\sim \mathcal{N}(0,1)$. With $c=\sqrt r$ and $1/\omega-1=-r$, the generating function $e^{xt-t^2/2}=\sum_k\mathrm{He}_k(x)t^k/k!$ gives $\E[e^{tX/\sqrt\omega-t^2/2}]=\E[e^{tc\varepsilon-t^2c^2/2}]$, so $\E[\mathrm{He}_k(X/\sqrt\omega)]=r^{k/2}\,\E[\mathrm{He}_k(\varepsilon)]$. Odd terms vanish by symmetry, and $\mathrm{He}_2(1)=0$, so
\[
\chi^2_1=\sum_{k\ge4,\ k\text{ even}}\frac{\mathrm{He}_k(1)^2}{k!}\,r^k=\frac{r^4}{6}+\frac{16^2}{720}\,r^6+\cdots,
\]
whose first term is of fourth order because the mixture matches $\mathcal{N}(0,\omega)$ in its first three moments. By Cram\'er's inequality, $|\mathrm{He}_k(x)|\le K\sqrt{k!}\,e^{x^2/4}$ with $K<1.0865$, so $\mathrm{He}_k(1)^2/k!\le K^2e^{1/2}<1.95$, and
\[
\chi^2_1\le\frac{r^4}{6}+\frac{1.95\,r^6}{1-r^2}.
\]
Since $b=r/(1-r)$, we have $b^4/6=r^4(1-r)^{-4}/6$ and $(1-r)^{-4}\ge1+4r+10r^2$. It therefore suffices that $1.95\,r^2/(1-r^2)\le\frac23r+\frac53r^2$. For $r\le\frac12$, the left side is at most $2.6r^2$, and the difference is at least $r(\frac23-0.94r)>0$. Hence $\chi^2_1\le b^4/6$ for $b\le1$. For $n$ independent units, $1+\chi^2=(1+\chi^2_1)^n\le e^{nb^4/6}$. \qed

\paragraph{(b)} Let $s_i=\langle v,y_i\rangle$, which are iid with variance $v^\top\Sigma v+\langle v,\nu\rangle^2$. Under the null hypothesis the $s_i$ are Gaussian, and $\sqrt n$ times the sample excess kurtosis converges to $\mathcal{N}(0,24)$, which gives the asymptotic level. Under the alternative, $s_i$ is a symmetric two-point mixture plus Gaussian noise, with excess kurtosis $\kappa_v=-2b_v^2/(1+b_v)^2$ and finite moments of every order, so the sample excess kurtosis equals $\kappa_v+O_P(n^{-1/2})$. The test therefore rejects with probability tending to one when $\sqrt n\,|\kappa_v|\to\infty$, that is, when $n\,(b_v/(1+b_v))^4\to\infty$. \qed

\paragraph{(c)} Let $s_i=\langle v,y_i\rangle$. Under the alternative, $s_i$ is an equal mixture of $\mathcal{N}(\pm a,\tau^2)$ with $a=|\langle v,\nu\rangle|$ and $\tau^2=\mathrm{Var}[\langle v,w_i\rangle]$, so $b_v=a^2/\tau^2$. An equal mixture of two normal laws with equal variance is unimodal if and only if its centers are at most two standard deviations apart, that is, $2a\le2\tau$, or $b_v\le1$. In that case the alternative law belongs to the null hypothesis, so the probability that any level-$\alpha$ test rejects under it is at most $\alpha$, for every $n$. If $b_v>1$, the law $F$ of $s_i$ is bimodal and its dip, the sup-norm distance from $F$ to the set of unimodal distribution functions, is positive. The dip is $1$-Lipschitz in the sup norm, so the dip of the empirical distribution function converges to that of $F$ by the Glivenko--Cantelli theorem. Under any unimodal law, $\sqrt n$ times the empirical dip is bounded in probability, and the uniform law is asymptotically least favorable~\citep{hartigan1985dip}, so the critical value of the level-$\alpha$ test is $O(n^{-1/2})$ and the power tends to one. \qed

\paragraph{Simulation.} With $s_i=z_i\sqrt b+g_i$ and $g_i\sim \mathcal{N}(0,1)$, 2{,}000 replicates per point, the kurtosis test (level $0.05$) reaches power $0.5$ at $b=0.78$, $0.45$ and $0.28$ for $n=400$, $1{,}600$ and $6{,}400$, so that $n(b/(1+b))^4=14.8$, $14.7$ and $14.2$; at $n=100$ it does not reach power $0.5$ for $b\le1$. A test that knows the noise level (rejecting when $\sum_is_i^2$ exceeds its $\chi^2_n$ quantile) reaches power $0.5$ at $b=0.25$, $0.12$, $0.057$ and $0.029$ for $n=100$, $400$, $1{,}600$ and $6{,}400$, so that $\sqrt n\,b\approx2.3$--$2.5$.

\section{Least-squares fit of the archetypal object}

Let $r_{ij}=x_{ij}-\mu(\tau_{ij})$, $\rho_{ij}=\rho(\tau_{ij})$ and $d=\delta u$. A unit on branch $z_i$ has mean $\mu(\tau_{ij})+z_i\rho_{ij}d$, so the least-squares fit with one archetype per branch, given $\mu$ and $\rho$, minimizes
\[
L(d,z)=\sum_{i=1}^n\sum_{j}\big\|r_{ij}-z_i\rho_{ij}d\big\|^2 .
\]
Since $\sum_j\rho_{ij}^2=R_i$ and $\sum_j\rho_{ij}r_{ij}=\sqrt{R_i}\,y_i$ by Definition~2,
\[
L(d,z)=\sum_{i,j}\|r_{ij}\|^2-2\Big\langle\sum_iz_i\sqrt{R_i}\,y_i,\,d\Big\rangle+\|d\|^2\sum_iR_i .
\]
For fixed $z$, the minimizer is $\hat d=\sum_iz_i\sqrt{R_i}\,y_i/\sum_iR_i$, and
\[
L(\hat d,z)=\sum_{i,j}\|r_{ij}\|^2-\frac{\|\sum_iz_i\sqrt{R_i}\,y_i\|^2}{\sum_iR_i}.
\]
The fit therefore maximizes $z^\top Wz$ over $z\in\{\pm1\}^n$, where $W_{ik}=\sqrt{R_iR_k}\,\langle y_i,y_k\rangle$. With equal exposures $R_i=R$, $W=R\,YY^\top$, where $Y$ has rows $y_i^\top$. Replacing $z$ by a real vector of norm $\sqrt n$ gives the top eigenvector of $YY^\top$, which is proportional to $Y\hat v$ with $\hat v$ the top eigenvector of $\sum_iy_iy_i^\top$. Its signs are $\sign\langle y_i,\hat v\rangle$, the labels of Algorithm~1 without sample splitting; this is the relaxation of \citet{ding2004kmeans} for $k$-means with two clusters. Minimizing $L$ alternately over $z$, which gives $z_i=\sign\langle y_i,d\rangle$, and over $d$, which gives $\hat d$, is Lloyd's algorithm on the summaries with centers $\pm\sqrt{R_i}\,d$. With unequal exposures, the relaxation weights unit $i$ by $\sqrt{R_i}$, and its signs are those of $\langle y_i,\hat v_R\rangle$, with $\hat v_R$ the top eigenvector of $\sum_iR_iy_iy_i^\top$.

\section{Archetypal analysis baseline}

The baseline fits archetypal analysis to the pooled observations of all units, without the matched filter. The observations are centered and projected onto the principal components whose eigenvalues exceed the Marchenko--Pastur edge $\sigma^2(1+\sqrt{p/N})^2$, where $N$ is the number of observations, keeping between 2 and 10 components. Let $d$ be the number of components kept. Archetypal analysis is fitted with $k=2,\dots,6$ archetypes using the \texttt{archetypes} package~\citep{alcacer2025archetypes}, with nonnegative least-squares updates and FurthestSum initialization. The number $k$ is chosen by the Gaussian BIC
\[
Nd\log\frac{\mathrm{RSS}_k}{Nd}+K\log(Nd),
\]
where $\mathrm{RSS}_k$ is the residual sum of squares with $k$ archetypes and $K$ is the number of parameters. Archetype-only BIC counts the $kd$ archetype coordinates, $K=kd$. Weight-counting BIC also counts the $k-1$ free mixture weights of each observation, $K=kd+N(k-1)$.

An archetype is \emph{late} if the observations after $\tau^\ast$ use it more, on average, than the observations before $\tau^\ast$. For each unit, the weights on the late archetypes are averaged over its observations after $\tau^\ast$, and the unit is assigned to the late archetype with the largest average weight. A branch is reported when at least two late archetypes each dominate at least 5\% of units. To score assignment, the late archetypes are grouped into two branches in the way that best matches the true labels. For the label-free grouping used on LARRY, units are instead split into two groups by 2-means on their averaged late-archetype weights.

\section{Slingshot baseline}

Slingshot~\citep{street2018slingshot} is run through its Python port~\citep{moss2024pyslingshot}. The observations are pooled and projected as for archetypal analysis (Appendix~G), and clustered with a Gaussian mixture whose number of components, from 2 to 10, is chosen by BIC. The start cluster is the one with the smallest mean progression time, and Slingshot fits its tree of clusters and its principal curves with five epochs. A branch is reported when the tree has two or more lineages. If curve fitting fails on the BIC-best clustering, which happens for some degenerate lineages, the next-best clustering by BIC is used, and a draw in which every clustering fails is counted as a failed fit. Each unit is assigned to the lineage with the largest weight averaged over its observations after $\tau^\ast$, and the lineages are grouped into two branches as the archetypes are. The curve projection of the port is replaced by a compiled loop that performs the same arithmetic.

\section{Deep clustering baseline}

The baseline follows VaDER~\citep{dejong2019vader}. A GRU reads each unit's sequence of pairs $(\tau_{ij},x_{ij})$, and its last state gives the mean and log-variance of a four-dimensional latent code. A decoder with two hidden layers maps the latent code and each progression time to the observation at that time, so units may be observed at different times. The latent prior is a mixture of Gaussians, trained with the objective of \citet{jiang2017vade}. VaDER uses LSTMs and handles missing values; our observations are complete, and we use a GRU. Training is full-batch with Adam (learning rate $10^{-3}$): 300 steps of autoencoder pretraining, a two-component Gaussian mixture fitted to the latent codes as initialization, and 300 steps of the joint objective. The number of components, from one to four, is chosen by BIC on the pretrained latent codes, and a branch is reported when it is at least two. Units are assigned by their most probable component under the two-component model. The settings were fixed before any run and are the same for every dataset. The model is implemented in JAX.

\section{Learned progression time}

If the matched filter uses learned progression times $\hat\tau_{ij}$, two effects appear. First, the branch signal shrinks to the effective exposure
\[
R_{\mathrm{eff},i}=\frac{\big(\sum_j\rho(\hat\tau_{ij})\rho(\tau_{ij})\big)^2}{\sum_j\rho(\hat\tau_{ij})^2}\le R_i,
\]
by the Cauchy--Schwarz inequality, which lowers the effective signal-to-noise ratio. Second, $y_i$ gains the term $R_i^{-1/2}\sum_j\rho(\hat\tau_{ij})\big(\mu(\tau_{ij})-\mu(\hat\tau_{ij})\big)$, which points, to first order, along the trunk tangent $\mu'$. This term is present under the null hypothesis too, so a variance-based test such as $T$ can declare a branch that does not exist. Projecting the summaries onto the orthogonal complement of the subspace spanned by $\{\mu(s)-\mu(t)\}$ removes it, and a branch is lost only if $u$ lies in that subspace. Label delay that varies across units causes both effects.

\section{Further remarks}

\paragraph{Model selection by description length.} A bit-counting argument suggests that the choice of code decides which threshold a description-length criterion tracks. A two-part code that transmits each unit's branch pays about one bit per unit and saves about $\snr^2/(2\ln2)$ bits per unit, so it admits a branch near $\snr^2\approx2\ln2$ and tracks the assignment threshold. A mixture code that sums over assignments is a likelihood-ratio criterion and can track the detection threshold. Making this argument formal is future work.

\paragraph{Extensions.}
\emph{Unequal exposure:} the converse of Theorem~4 holds with $n\snr^4$ replaced by $\sum_i\snr_i^4$, and weighting units by $R_i$ in $T$ gives achievability when $(\delta^2/\sigma^2)(\sum_iR_i^2)^{1/2}\gtrsim\sqrt p$.
\emph{Unbalanced branches:} with a fraction $\pi\ne\frac12$ of units on one branch, the mixture becomes asymmetric, and its mean carries information about the branch direction.
\emph{More than two branches:} second-moment bounds for $k$-component mixtures~\citep{banks2018information} are a natural start.
\emph{Vertex recovery:} the estimate $\hat b_\pm=\hat{\bar b}\pm\hat\delta\hat u$ has error of order $\delta\sin\angle(\hat u,u)+|\hat\delta-\delta|$, which Theorem~7 controls.
\emph{High dimension:} in the regime $p\gtrsim n$, spectral methods fail below the Baik--Ben Arous--P\'ech\'e transition~\citep{baik2005phase}.

\section{Notch depth}

We verify the claim in the caption of Figure~1. In the equal-length parametrization with the trunk reduced to the exit point $c$, each branch hull $H_\pm$ is the segment $[c,b_\pm]$, and the notch is the interior of the triangle $(c,b_+,b_-)$. For a point of the triangle, take the smaller of its distances to the lines through $[c,b_+]$ and $[c,b_-]$. Over the triangle this is largest on the bisector of the angle at $c$, where the two distances are equal and grow linearly with the distance from $c$; the bisector point of the triangle farthest from $c$ is the midpoint $\bar b$ of $[b_+,b_-]$. With $c$ at the origin, $\bar b=\kappa\cos(\theta/2)s$, with $s$ the unit bisector of Section~2, and $[c,b_+]$ has unit direction $w=\cos(\theta/2)s+\sin(\theta/2)u$, so the distance from $\bar b$ to that line is
\begin{align*}
\|\bar b-\langle\bar b,w\rangle w\|&=\kappa\cos(\theta/2)\sin(\theta/2)\\
&=\tfrac{\kappa}{2}\sin\theta=\delta\cos(\theta/2).
\end{align*}
The foot of the perpendicular, at distance $\kappa\cos^2(\theta/2)\le\kappa$ from $c$, lies on the segment, so this is also the distance to the segment.

\section{Observation schedules}

This section gives the figure for the schedule experiment in Section~4.

\begin{figure}[h]
\centering
\input{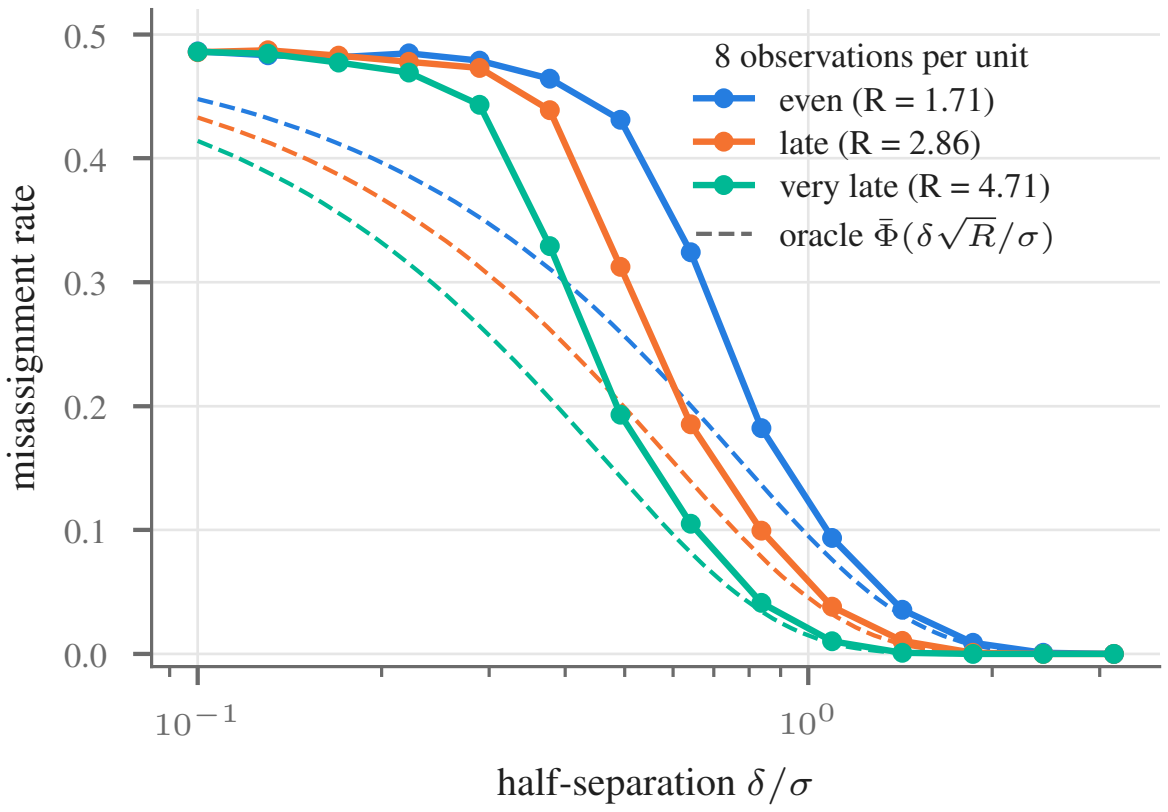}
\caption{\textbf{Late observations carry more information} (simulated; $n=800$, $p=100$, 50 replicates per point). Each unit has 8 observations, spread evenly over $[0,1]$, over $[0.5,1]$, or over $[0.75,1]$. Solid lines show Algorithm~1; dashed lines show the oracle $\Phibar(\delta\sqrt R/\sigma)$ for each schedule's exposure $R$.}
\end{figure}

\end{document}